\documentclass[10pt,twocolumn,letterpaper]{article}
\usepackage[pagenumbers]{cvpr}             % To produce the CAMERA-READY version
\usepackage{booktabs}
\usepackage{xcolor}
\definecolor{GroupColor}{RGB}{70,106,145}
\usepackage{multirow}
\usepackage{tabularx}
\usepackage{placeins}
\newcommand{\cmark}{\textcolor{green!60!black}{\ding{51}}}
\newcommand{\xmark}{\textcolor{red!70!black}{\ding{55}}}
\usepackage{pifont}

\definecolor{cvprblue}{rgb}{0.21,0.49,0.74}
\usepackage[pagebackref,breaklinks,colorlinks,allcolors=cvprblue]{hyperref}

\def\confName{CVPR}
\def\confYear{2027}

\title{GeoScaleSeg: Scale-Consistent Instruction-Driven Segmentation for \\Remote Sensing}

\author{
Dongchen Si$^{1}$, Di Wang$^{1,2 \dagger}$, Mingzhen Xu$^{1}$, Erzhong Gao$^{3}$, Jing Zhang$^{1}$, Bo Du$^{1,2 \dagger}$ \\ [2pt]
$^{1}$ Wuhan University,
$^{2}$ Zhongguancun Academy,
$^{3}$ University of Science and Technology of China \\
\small\textcolor{cvprblue}{
\texttt{
\href{mailto:dochsi@outlook.com}{dochsi@outlook.com};
\href{mailto:d_wang@whu.edu.cn}{d\_wang@whu.edu.cn};
\href{mailto:dubo@whu.edu.cn}{dubo@whu.edu.cn}
}}}

\begin{document}
\maketitle
\renewcommand\thefootnote{$\dagger$}
\footnotetext{Corresponding authors.}%
\begin{abstract}
Remote sensing (RS) imagery exhibits wide-ranging ground sampling distances (GSDs), leading to drastic differences in object scales and spatial details. However, existing instruction-driven segmentation models largely overlook GSD variations, limiting their cross-resolution localization and boundary delineation capabilities. To bridge this gap, we introduce \textbf{GeoScaleSeg-1M}, the first million-scale multi-GSD instruction segmentation dataset curated via an automated mask-filtering and reasoning-guided generation pipeline. Spanning GSDs from 0.05\text{m} to 153\text{m}, GeoScaleSeg-1M contains 768\text{K} images, 50 categories, 2.24\text{M} mask instances, and $1\text{M}$ image--mask--instruction triplets, alongside \textbf{GeoScaleSeg-Bench} for holistic cross-scale evaluation. Furthermore, we propose \textbf{GeoScaleSeg}, a scale-aware vision-language model employing a dual-branch teacher--student training paradigm with single-branch inference. To align cross-scale representations, GeoScaleSeg incorporates \textbf{Hierarchical Region-Balanced Spatial Consistency (HRSC)} to stabilize macro-level backbone features for small and multi-scale targets, and \textbf{Semantic-Conditioned Affinity Distillation (SCAD)} to preserve micro-level boundary structures within the pixel decoder. Extensive experiments show that GeoScaleSeg achieves state-of-the-art performance on GeoScaleSeg-Bench and demonstrates strong zero-shot and multi-task generalization. Codes will be available at
\href{https://github.com/Dongtcs/GeoScaleSeg}{\textcolor{blue}{GeoScaleSeg}}.
\end{abstract}

\section{Introduction}

Instruction-driven segmentation leverages natural language instructions to guide pixel-level mask generation, aligning human intent with visual perception across modalities~\cite{lai2024lisa,ren2024pixellm,xia2024gsva,rasheed2024glamm,zhang2024psalm}. This paradigm is increasingly extending beyond natural images to remote sensing (RS) imagery ~\cite{ni2026unigeoseg,shu2026earthmind,si2026spex,ou2025geopix,shabbir2025geopixel}. By reducing reliance on predefined closed-set categories, it enables on-demand and flexible interpretation of complex geospatial scenes, offering broad utility in environmental monitoring~\cite{alotaibi2024artificial,Shin2022ReviewMO}, urban planning~\cite{WELLMANN2020103921,li2024deep}, and disaster response~\cite{wang2026disasterm3,boroujeni2025toward}.

\begin{figure}[t]
    \centering
    \includegraphics[width=1.0\linewidth]{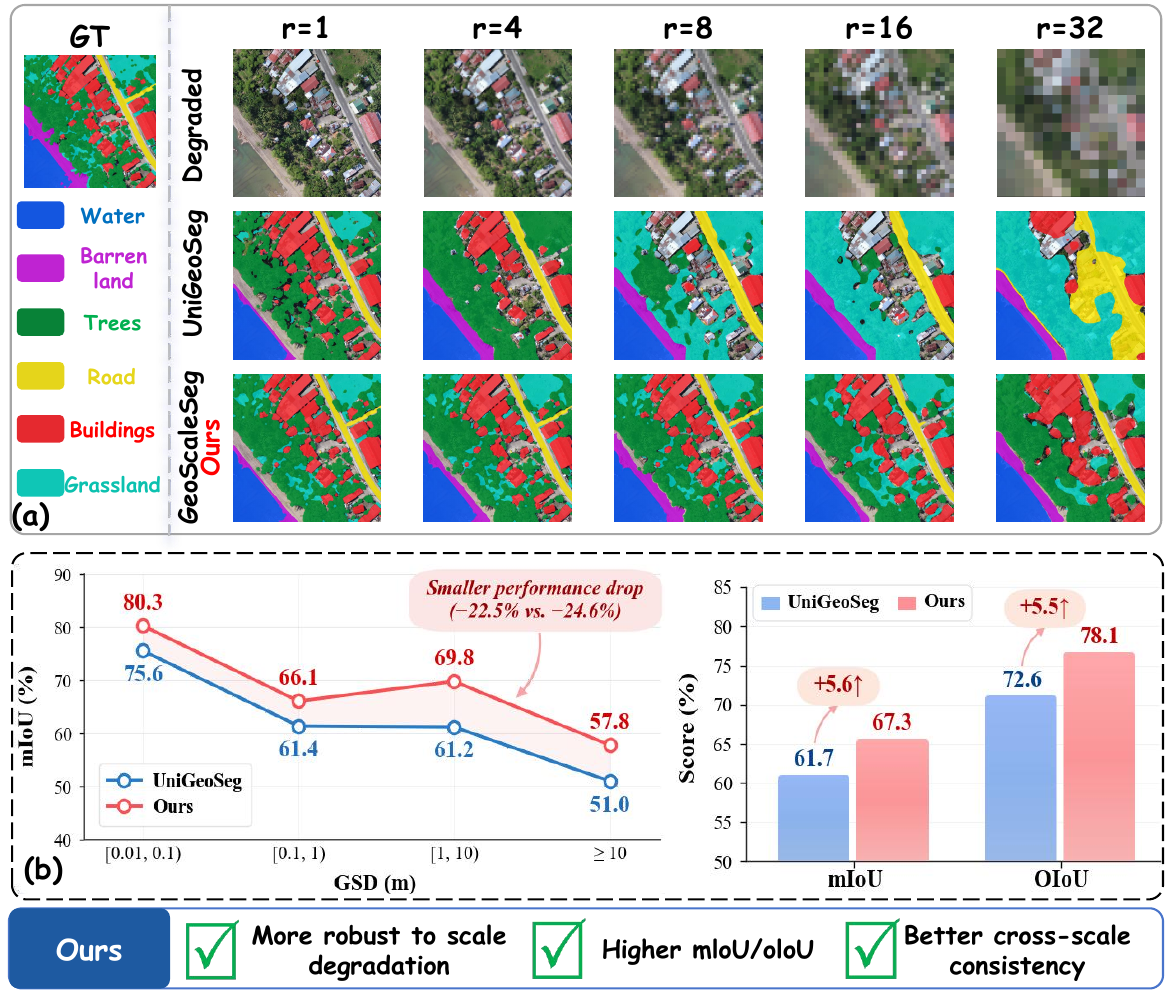}
    \caption{Cross-scale comparison between UniGeoSeg and GeoScaleSeg. (a) Under progressive downsampling degradation ($r \in \{1, 4, 8, 16, 32\}$), GeoScaleSeg still preserves sharp contours. (b) Across GSD ranges, GeoScaleSeg (red) suffers smaller drops and achieves higher mIoU/oIoU.}
    \label{fig:ABSTRACT}
\end{figure}

Despite these advances, existing RS multimodal large language models (MLLMS)~\cite{muhtar2024lhrs,kuckreja2024geochat,zhang2024earthgpt,hu2025rsgpt} remain limited in their ability to maintain consistent visual representations and pixel-level spatial awareness across varying ground sampling distances (GSDs), as shown in Fig.~\ref{fig:ABSTRACT}. Current methods primarily rely on generic cross-modal feature alignment and do not explicitly account for GSD-induced variations in local geometric structures or the resulting changes in high-level visual representations. Consequently, they struggle to preserve fine boundary details and consistent semantic discrimination across resolutions, limiting their cross-GSD segmentation performance in complex remote sensing scenes.

To address these challenges, we construct \textbf{GeoScaleSeg-1M}, a large-scale instruction-driven segmentation dataset for remote sensing imagery spanning diverse GSDs. It comprises 768,034 images, 50 semantic categories, 1 million image--mask--instruction triplets, and 2,238,709 segmentation masks, covering diverse real-world scenes and object types. To curate GeoScaleSeg-1M at scale, we develop a reasoning-guided pipeline that automates mask filtering and instruction generation. By orchestrating MLLM and integrating heterogeneous public datasets, this pipeline generates high-quality supervision enriched with contextual semantics, supporting fine-grained segmentation across varying spatial resolutions. Furthermore, we establish \textbf{GeoScaleSeg-Bench} to systematically evaluate segmentation performance and cross-scale generalization. This benchmark covers diverse remote sensing scenes spanning a wide range of GSDs, enabling a comprehensive evaluation of cross-resolution segmentation, contextual understanding, and spatial reasoning.

Building upon the proposed dataset and benchmark, we introduce GeoScaleSeg, a scale-aware vision-language model for instruction-driven remote sensing segmentation. To accommodate substantial GSD variations without increasing inference overhead, GeoScaleSeg adopts a weight-sharing dual-branch training paradigm with a single-branch inference architecture. To improve cross-scale perception, we propose two complementary mechanisms. First, Hierarchical Region-Balanced Spatial Consistency (HRSC) employs foreground-background spatial reweighting to mitigate feature degradation for small objects and enforce semantic invariance across resolutions throughout the hierarchical backbone. Second, Semantic-Conditioned Affinity Distillation (SCAD) introduces a decoupled instruction-gating subspace within the pixel decoder to modulate local neighborhood affinities and distill fine-grained boundary structures without interfering with mask queries. Together, HRSC stabilizes macro-level semantic representations, while SCAD preserves micro-level geometric structures, thereby enabling robust segmentation across scales. Extensive experiments demonstrate that GeoScaleSeg achieves state-of-the-art performance on GeoScaleSeg-Bench and multiple public benchmarks, while exhibiting strong zero-shot adaptability and open-world generalization. Our main contributions are summarized as follows:

\begin{itemize}
    \item We introduce \textbf{GeoScaleSeg-1M}, a comprehensive instruction-driven remote sensing segmentation dataset encompassing 768,034 multi-GSD images, 2,238,709 segmentation masks, and 1M image--mask--instruction triplets across 50 categories. To facilitate rigorous evaluation, we also curate \textbf{GeoScaleSeg-Bench}, a dedicated benchmark tailored for cross-scale segmentation, contextual comprehension, and geospatial reasoning.
    \item We propose \textbf{GeoScaleSeg}, a scale-consistent vision-language model that integrates a dual-branch teacher--student paradigm with two complementary objectives, HRSC and SCAD, to preserve high-level semantics and fine-grained structures across varying GSDs.
    \item Extensive evaluations on GeoScaleSeg-Bench and multiple public benchmarks verify that GeoScaleSeg outperforms existing state-of-the-art methods, demonstrating remarkable zero-shot transferability to arbitrary spatial resolutions and open-world geospatial scenes.
\end{itemize}
\section{Related Work}

\subsection{Instruction-Driven Segmentation}

Instruction-driven segmentation bridges natural language and pixel-level perception by equipping MLLMs with mask generation mechanisms. The prevailing paradigm couples MLLMs with external decoders (e.g., SAM2~\cite{ravi2025sam} or Mask2Former~\cite{cheng2022masked}), where models like LISA~\cite{lai2024lisa}, PixelLM~\cite{ren2024pixellm}, Sa2VA~\cite{yuan2026sa2va}, and PSALM~\cite{zhang2024psalm} use LLM hidden states to condition instance mask prediction. Conversely, decoder-free methods cast segmentation as native autoregressive generation, either quantizing masks into discrete tokens for next-token prediction (SAMTok~\cite{zhou2026samtok}) or formatting them as text sequences (Text4Seg~\cite{lan2025text4seg}). However, tailored for natural scenes, these frameworks struggle on RS imagery, where top-down appearances, vast spatial coverage, dense instances, and repetitive textures severely impede precise localization and boundary delineation.

\subsection{Instruction-Driven Segmentation in Remote Sensing}

Within remote sensing, recent studies including Lisat~\cite{quenum2026lisat}, GeoPixel~\cite{shabbir2025geopixel}, SegEarth-R1~\cite{li2025segearth}, SegEarth-R2~\cite{xin2026segearth}, UniGeoSeg~\cite{ni2026unigeoseg}, and Think2Seg-RS~\cite{zhang2026bridging} adapt MLLM-based segmentation to geospatial imagery. By generating pixel-level masks from both explicit target descriptions and reasoning-intensive queries, these frameworks enable high-precision interpretation across overhead scenes characterized by vast spatial coverage, dense instances, and repetitive textures. Concurrently, efforts such as EarthMind~\cite{shu2026earthmind}, SPEX~\cite{si2026spex}, and TerraScope~\cite{Shu_2026_CVPR} extend instruction-driven reasoning segmentation to multi-sensor observation data. However, these approaches focus predominantly on single-scale interpretation or modality expansion while overlooking the fact that satellite imaging mechanisms inherently induce substantial variations in GSD, causing existing RS instruction-driven segmentation models to suffer severe performance degradation across varying GSDs.

\section{GeoScaleSeg-1M Dataset and GeoScaleSeg-Bench} \label{sec:dataset}
We construct \textbf{GeoScaleSeg-1M}, a large-scale instruction-driven segmentation dataset for remote sensing imagery, covering a wide range of GSDs from $0.05$ m to $153$ m. It comprises 768,034 images, 50 semantic categories, and 1 million image--mask--instruction triplets. To ensure high-quality data curation at scale, we develop a four-stage semi-automated data generation pipeline.
\subsection{Data Generation and Filtering}

\noindent \textbf{Stage 1: Data Preparation and Filtering.} We unify multiple pixel-annotated public RS datasets into a standardized format; however, inherent label noise across heterogeneous sources still severely degrades supervision quality. To address this, we introduce InternVL3-38B~\cite{zhu2025internvl3} as a perceptual discriminator and design an automated mask filtering mechanism. Specifically, we render mask contours onto original images to delineate target spatial extents, utilizing high-contrast colors to maximize the visual distinction between internal and external target features. Leveraging the outlined image and color category priors, the model conducts interpretable binary verification on candidate regions to filter out low-quality noise, retaining only high-confidence regions for downstream instruction generation.

\noindent \textbf{Stage 2: Instruction Prompt Construction.} Using GPT-4o~\cite{hurst2024gpt} with task-specific prompt templates, we generate four complementary types of instructions to diversify supervision signals: \textbf{(i) Scene-analysis segmentation} integrates global scene understanding with target mask generation, providing context-aware reasoning and segmentation supervision; \textbf{(ii) Direct semantic segmentation} generates pixel-level masks for specified target categories without preceding scene or attribute analysis; \textbf{(iii) Attribute-analysis segmentation} examines the visual and spatial attributes of target categories before mask generation, providing attribute-aware reasoning and segmentation supervision; and \textbf{(iv) Category-free scene description} generates holistic image descriptions without specifying target categories or predicting segmentation masks, providing scene-level language supervision. 

\noindent \textbf{Stage 3: Reasoning-guided Answer Generation.} To mitigate MLLM hallucinations, we design a Chain of Thought (cot) driven response generation strategy based on InternVL3-78B~\cite{zhu2025internvl3}. First, the model conducts hierarchical visual-semantic parsing, progressing from global scene comprehension to the fine-grained attribute characterization, spatial layout, and structural relations of instruction-relevant targets. This parsed rationale then serves as an explicit visual prior to guide the derivation of visually grounded final responses. To achieve precise text--mask alignment, we further parse the target semantic categories within the response and format them as \texttt{<p>category</p>[SEG]}, where boundary tags \texttt{<p>...</p>} demarcate the target text span and \texttt{[SEG]} acts as the associated segmentation token, establishing an explicit mapping between textual entities and mask supervision.

\noindent \textbf{Stage 4: Quality Control and Verification.} To ensure corpus-wide reliability, we randomly sample 2,000 QA pairs from each constituent dataset using a fixed random seed and subject them to a two-stage cascaded quality audit. In Stage~1, Qwen2.5-VL-72B~\cite{bai2025qwen25vltechnicalreport} independently assigns scores ranging from 0 to 10 to the CoT rationale and final response, with their average serving as the initial score for each sample. Samples with initial scores below 8 retain their original scores without further review, whereas those scoring $\ge 8$ undergo cross-verification by Intern-S1~\cite{bai2025interns1scientificmultimodalfoundation} under the same evaluation criteria, with the resulting updated average scores retained. Finally, we calculate the mean score across all sampled pairs to obtain the dataset-level quality score. Rather than filtering individual samples, this score serves as a strict batch-level acceptance criterion: any batch with a mean score below 8 is entirely regenerated and subjected to the same quality audit again. Further details of the overall workflow are provided in the Appendix.

\begin{figure}[t]
    \centering
    \includegraphics[width=1.0\linewidth]{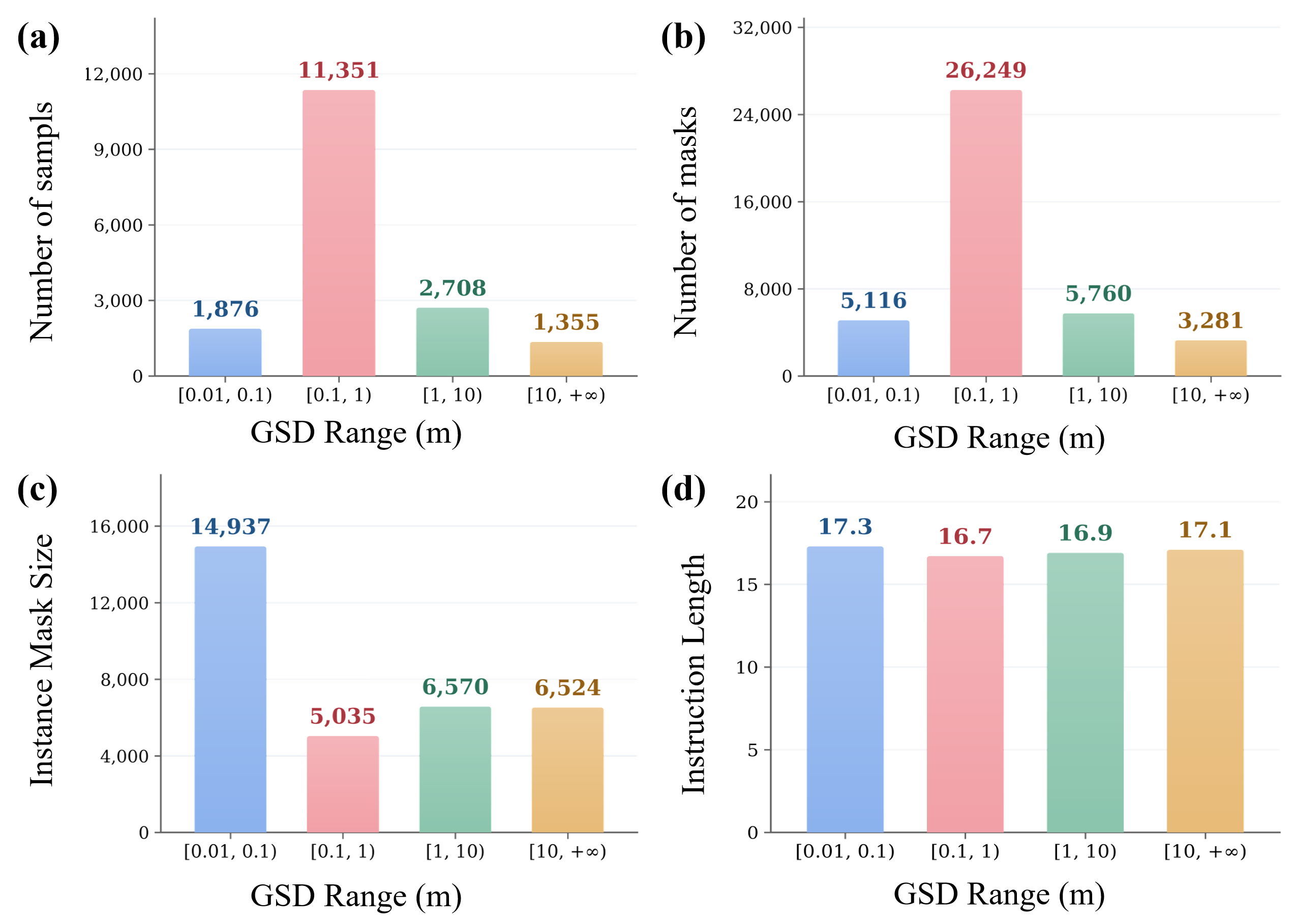}
   \caption{Statistical distribution of GeoScaleSeg-Bench across different GSD ranges: (a) number of samples, (b) number of segmentation masks, (c) average size of mask instances, and (d) average instruction length.}
    \label{fig:dataset_statis}
\end{figure}

\subsection{GeoScaleSeg-Bench} 

To comprehensively assess cross-resolution generalization in remote  sensing scenes for existing instruction-driven segmentation models, we curate a comprehensive, multi-level GSD evaluation benchmark, GeoScaleSeg-Bench, from GeoScaleSeg-1M, which consists of high-quality samples strictly verified by multiple domain experts. As shown in Fig.~\ref{fig:dataset_statis} (a)--(b), 17,290 samples containing 40,406 instance masks fall within four representative GSD intervals, with 26,249 masks residing in the prevalent $0.1\text{--}1\,\mathrm{m}$ observation regime. Notably, GeoScaleSeg-Bench decouples spatial scale variation from linguistic complexity: while average instance size fluctuates sharply across resolutions (from 14,937 pixels at $0.01\text{--}0.1\,\mathrm{m}$ to 5,035 pixels at $0.1\text{--}1\,\mathrm{m}$, Fig.~\ref{fig:dataset_statis}(c)), instruction length remains tightly controlled at around 17 words across all intervals (Fig.~\ref{fig:dataset_statis}(d)). This design ensures that performance variations directly reflect cross-scale visual adaptability rather than linguistic bias, providing a robust benchmark to uncover the bottlenecks of existing models across varying GSDs.

\section{GeoScaleSeg}
\begin{figure*}[h]
    \centering
    \includegraphics[width=0.94\linewidth]{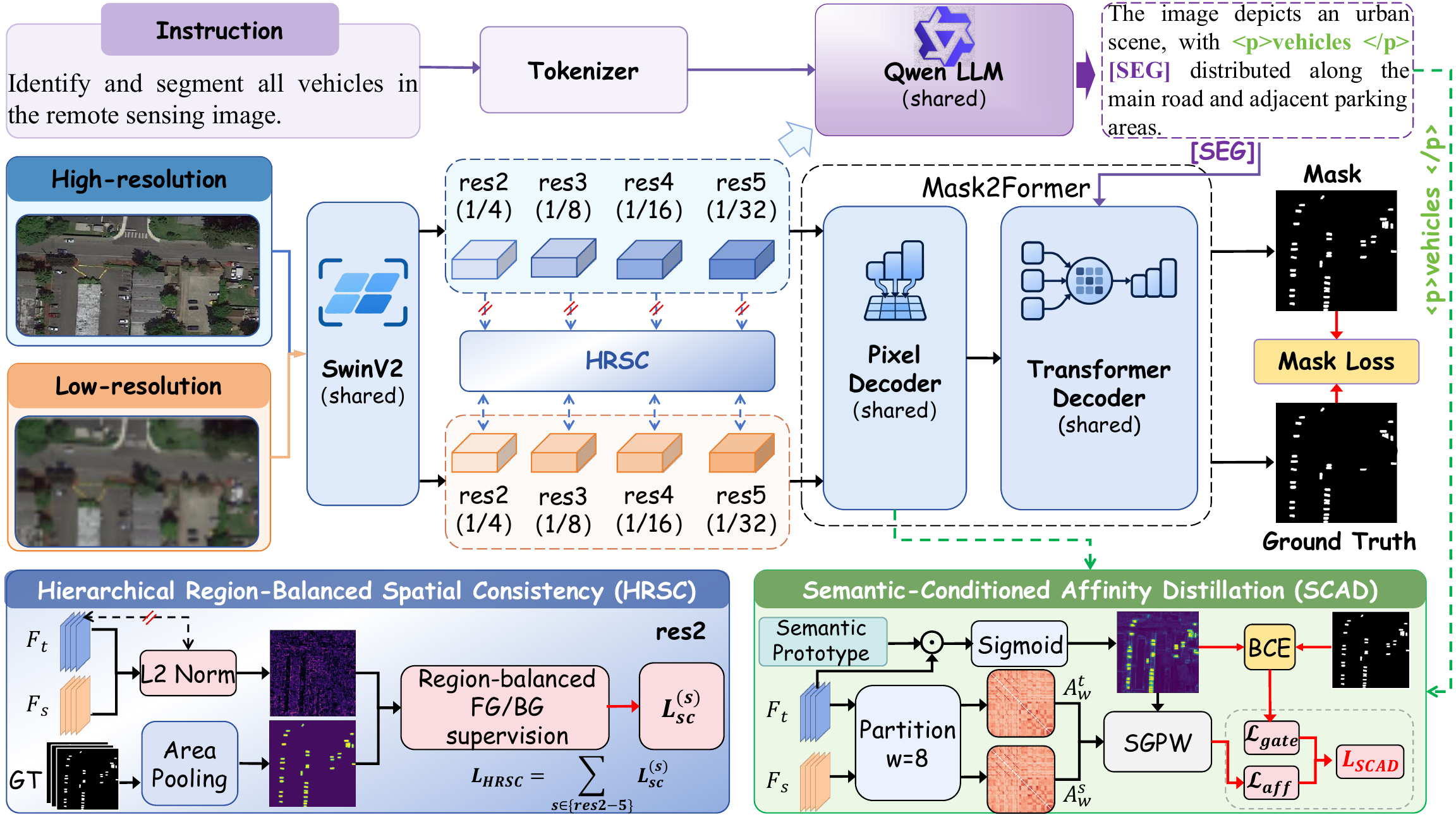}
    \caption{Overall framework of GeoScaleSeg. The upper part illustrates the model architecture and processing pipeline, while the lower part details the proposed two key modules, HRSC and SCAD.}
    \label{fig:model_struct}
\end{figure*}

% \subsection{Overview}
To address cross-scale instruction segmentation challenges induced by GSD variations, we propose GeoScaleSeg. As illustrated in Fig.~\ref{fig:model_struct}, the framework comprises three core components: (1) a Multi-scale Visual Encoder extracting hierarchical features for robust representation; (2) a Large Language Model (LLM) parsing instructions and performing joint reasoning to synthesize structured text; and (3) a Pixel Decoder leveraging a decoupled mechanism to parse target entities and queries (\texttt{<p>category</p>} and \texttt{[SEG]} tokens) and fuse them with multi-scale features for precise mask generation. The performance gains of GeoScaleSeg primarily stem from two core mechanisms co-designed across the encoding and decoding stages: Hierarchical Region-Balanced Spatial Consistency (HRSC), and Semantic-Conditioned Affinity Distillation (SCAD). Respectively addressing cross-scale visual representation stability and instruction-guided local spatial structure modeling, these two mechanisms synergistically enhance the model's cross-scale segmentation capability.

\subsection{Hierarchical Region-Balanced Spatial Consistency}

RS images acquired by different satellites exhibit substantial variations in GSD, posing significant challenges to instruction-driven segmentation. To address this issue, we propose Hierarchical Region-Balanced Spatial Consistency (HRSC), which promotes cross-scale feature alignment through region-level consistency learning during visual encoding, as illustrated in Fig.~\ref{fig:model_struct}.

Specifically, we adopt a weight-sharing dual-branch paradigm, where the original image $I_t$ serves as the teacher and the degraded image $I_s$, upsampled to the original resolution, serves as the student. The shared visual backbone $f_\theta$ extracts four-stage features from both branches. To prevent mode collapse and ensure consistency learning, a stop-gradient operation is applied to the teacher branch:
\begin{equation}
\begin{cases}
\mathbf{F}_t^{(s)} = \text{sg}\left(f_\theta^{(s)}(I_t)\right),\\[1pt]
\mathbf{F}_s^{(s)} = f_\theta^{(s)}(I_s),
\end{cases}
\quad s \in \{\text{res2}, \text{res3}, \text{res4}, \text{res5}\}
\label{eq:dual_branch_features}
\end{equation}
where $\text{sg}(\cdot)$ denotes the stop-gradient operator.

At each stage $s$, we compute the spatial discrepancy $d^{(s)}(u)$ at each location $u$ as the cosine distance between the L2-normalized teacher and student features:
\begin{equation}
d^{(s)}(u) = 1 - 
\left\langle 
\operatorname{L2}\left(\mathbf{F}_t^{(s)}(u)\right), 
\operatorname{L2}\left(\mathbf{F}_s^{(s)}(u)\right) 
\right\rangle.
\label{eq:spatial_discrepancy}
\end{equation}

Since background regions typically occupy a large proportion of remote sensing images, uniformly aggregating spatial discrepancies may cause the background to dominate the optimization process, thereby weakening effective supervision of small foreground objects. To achieve region-balanced supervision, we construct category-specific spatial weight maps at each feature scale. 

Specifically, we apply area pooling separately to the foreground and background masks of category \(k\), yielding the corresponding foreground weight map \(w_k^{(s)}\) and background weight map \(w_{\mathrm{bg}}^{(s)}\). Each weight represents the proportion of foreground or background pixels within the image region corresponding to a given feature location.

To prevent foreground categories with larger spatial extents from dominating supervision, we adopt a macro-average strategy to ensure equal contributions from all active foreground categories. The set of active foreground categories at stage \(s\), denoted by \(\mathcal{K}_s^+\), is defined as:
\begin{equation}
\mathcal{K}_s^+ =
\left\{
k\in\mathcal{K}
\,\middle|\,
\sum_u w_k^{(s)}(u)>0
\right\},
\label{eq:active_categories}
\end{equation}
where $k$ indexes the queried categories, and $u$ denotes the spatial location.

The spatial discrepancies for the foreground and background regions are then computed separately as:
\begin{equation}
\left\{
\begin{aligned}
\ell_{\mathrm{fg}}^{(s)} &= \frac{1}{|\mathcal{K}_s^+|} \sum_{k\in\mathcal{K}_s^+} \frac{\sum_u w_k^{(s)}(u)d^{(s)}(u)}{\sum_u w_k^{(s)}(u)+\epsilon}, \\[6pt]
\ell_{\mathrm{bg}}^{(s)} &= \frac{\sum_u w_{\mathrm{bg}}^{(s)}(u)d^{(s)}(u)}{\sum_u w_{\mathrm{bg}}^{(s)}(u)+\epsilon},
\end{aligned}
\right.
\label{eq:fg_bg_discrepancy}
\end{equation}
where $\epsilon$ is a small constant for numerical stability.

Furthermore, we introduce region-level balancing to prevent either region from dominating the optimization. Let $\mathbb{I}_{\mathrm{fg}}^{(s)}$ and $\mathbb{I}_{\mathrm{bg}}^{(s)}$ denote binary indicators for the presence of foreground and background regions, respectively. The region-balanced loss at stage $s$ is defined as:
\begin{equation}
L_{\mathrm{sc}}^{(s)} =
\frac{
\mathbb{I}_{\mathrm{fg}}^{(s)}\ell_{\mathrm{fg}}^{(s)}
+
\mathbb{I}_{\mathrm{bg}}^{(s)}\ell_{\mathrm{bg}}^{(s)}
}{
\max\left(1, \mathbb{I}_{\mathrm{fg}}^{(s)} + \mathbb{I}_{\mathrm{bg}}^{(s)}\right)
}.
\label{eq:region_balanced}
\end{equation}
This design assigns equal weights to foreground and background supervision when both regions are present, regardless of their spatial proportions. Finally, the overall HRSC loss is obtained by aggregating across all four stages: 

\begin{equation}
L_{\mathrm{HRSC}} = \sum_{s \in \{\text{res2--5}\}} L_{\mathrm{sc}}^{(s)}.
\label{eq:overall_hrsc}
\end{equation}

\subsection{Semantic-Conditioned Affinity Distillation}
While HRSC enhances spatial feature consistency in the backbone, it remains limited in modeling local structural relationships. To address this limitation, we propose Semantic-Conditioned Affinity Distillation (SCAD), which leverages category semantics to guide local affinity distillation, encouraging the degraded branch to learn category-specific spatial structures from the original-image branch.

Specifically, we decouple the category semantic tokens \texttt{<p>...</p>} from the segmentation query tokens \texttt{[SEG]}, using them separately for spatial affinity modeling and mask prediction. For each queried category $k$ enclosed in a \texttt{<p>...</p>} span, we extract the corresponding category tokens and average-pool their LLM hidden states $\{\mathbf{h}_t^c\}_{t\in\mathcal{T}_k}$  from the teacher branch. We then apply stop-gradient to the pooled representation, followed by layer normalization, linear projection layer $g_\phi$, and L2 normalization, yielding the category semantic prototype $\mathbf{q}_k\in\mathbb{R}^C$.

Based on this prototype, we compute the semantic gate weight $W_k(u)$ for category $k$ at spatial location $u$ as:
\begin{equation}
W_k(u) = \sigma\left(
\frac{\mathbf{q}_k^\top \text{sg}\left(\mathbf{F}_t(u)\right)}{\tau}
\right),
\quad u\in\Omega,
\end{equation}
where $\mathbf{F}_t(u)$ denotes the teacher's visual feature at location $u$, $\sigma(\cdot)$ is the sigmoid function, $\tau$ is a temperature hyperparameter, and $\Omega=\{1,\ldots,H'\}\times\{1,\ldots,W'\}$ denotes the set of spatial locations on the feature map.

To ensure that the semantic gate accurately identifies category-specific regions, we optimize the projection module $g_\phi$ using a region-balanced binary cross-entropy (BCE) calibration loss. Let \(m_k\) denote the fractional foreground occupancy of category \(k\), obtained by projecting its ground-truth mask onto the 1/8-scale feature grid via area pooling. The gate calibration loss for category \(k\) is defined as:
\begin{equation}
\begin{aligned}
\mathcal{L}_{\mathrm{gate}, k} = -\frac{1}{2} \Bigg[ 
&\frac{\sum_{u\in\Omega} m_k(u)\log W_k(u)}
{\sum_{u\in\Omega} m_k(u) + \epsilon} \\
&+ \frac{\sum_{u\in\Omega} (1-m_k(u))\log(1-W_k(u))}
{\sum_{u\in\Omega} (1-m_k(u)) + \epsilon}
\Bigg].
\end{aligned}
\label{eq:scad_gate_loss}
\end{equation}
Notably, the stop-gradient operations on the teacher LLM representations and visual features ensure that $\mathcal{L}_{\mathrm{gate}, k}$ updates only the projection module $g_\phi$, without affecting the main LLM and visual feature representations.

Having calibrated the semantic gate, we proceed to formulate the local affinity distillation. First, we partition the channel-wise L2-normalized teacher and student feature maps, denoted as $\hat{\mathbf{F}}_t$ and $\hat{\mathbf{F}}_s$, into non-overlapping local windows of size $W\times W$ ($W=8$). Within each window $w$, the pairwise cosine affinities between spatial locations $a$ and $b$ are computed as:
\begin{equation}
\begin{aligned}
A_w^t(a,b) &= \langle \hat{\mathbf{F}}_t(a), \hat{\mathbf{F}}_t(b) \rangle,\\
A_w^s(a,b) &= \langle \hat{\mathbf{F}}_s(a), \hat{\mathbf{F}}_s(b) \rangle.
\end{aligned}
\end{equation}

To focus relational distillation on category-relevant spatial pairs, we construct the Semantic Gate Pairwise Weight (SGPW), denoted as $\omega_{k,w}(a,b)$, by computing the joint valid semantic response between locations $a$ and $b$:
\begin{equation}
\omega_{k,w}(a,b) = \text{sg}\left(W_k(a)\right) \cdot \text{sg}\left(W_k(b)\right) \cdot \mathbb{I}[a\neq b],
\end{equation}
where $\mathbb{I}[\cdot]$ is an indicator function that excludes self-affinities.

The category-conditioned $\ell_1$ affinity distillation loss is then formulated as:
\begin{equation}
\mathcal{L}_{\mathrm{aff}, k} =
\frac{
\sum_w \sum_{a,b\in w}
\omega_{k,w}(a,b)
\left|A_w^s(a,b) - \text{sg}\left(A_w^t(a,b)\right)\right|
}{
\sum_w \sum_{a,b\in w}\omega_{k,w}(a,b)+\epsilon
}.
\label{eq:scad_aff_loss}
\end{equation}

Since both the pairwise gate weights $\omega_{k,w}$ and teacher affinities $A_w^t$ are detached, $\mathcal{L}_{\mathrm{aff}, k}$ propagates gradients exclusively through the student features $\mathbf{F}_s$.

Finally, averaging $\mathcal{L}_{\mathrm{aff}, k}$ and $\mathcal{L}_{\mathrm{gate}, k}$ across active categories $\mathcal{K}_i^+$ and valid mini-batch samples $\mathcal{B}_+$ yields the overall SCAD objective:
\begin{equation}
L_{\mathrm{SCAD}} =
\frac{1}{|\mathcal{B}_+|}
\sum_{i\in\mathcal{B}_+}
\frac{1}{|\mathcal{K}_i^+|}
\sum_{k\in\mathcal{K}_i^+}
\left(
\mathcal{L}_{\mathrm{aff},i,k}
+
\mathcal{L}_{\mathrm{gate},i,k}
\right).
\label{eq:scad_total}
\end{equation}
Through this decoupled optimization, SCAD transfers category-conditioned local structural relationships from the teacher branch to the student branch, enhancing boundary delineation under varying spatial resolutions.
    
\section{Experiments}

\subsection{Experimental Setup}

\noindent\textbf{Implementation Details.} Our model adopts Qwen3-1.7B~\cite{qwen3technicalreport} as the language backbone, Swin Transformer v2-L~\cite{liu2021swinv2} as the visual encoder, and Mask2Former~\citep{cheng2022masked} as the segmentation decoder. The visual encoder, LLM, and segmentation decoder are initialized with their respective official pretrained weights. All input images are resized to $512 \times 512$ during both training and evaluation. The model is trained with bfloat16 precision. We employ the AdamW optimizer with an initial learning rate of $1\times10^{-4}$, together with a cosine annealing learning rate schedule. The overall training follows a three-stage paradigm:
\begin{itemize}
    \item \textbf{Stage 1: Visual Feature Alignment (1 epoch).} We train the visual encoder and projector on multi-GSD satellite images from EarthDial~\cite{soni2025earthdial} for visual alignment, keeping the LLM and Mask2Former frozen.
    
    \item \textbf{Stage 2: Instruction-Following Fine-Tuning (1 epoch).} We instruction-tune the LLM via LoRA on GeoScaleSeg-1M dataset, keeping all other modules frozen.
    
    \item \textbf{Stage 3: Joint Segmentation Optimization (3 epochs).} We unfreeze the visual encoder and Mask2Former, jointly optimizing the entire framework with the proposed HRSC and SCAD modules.
\end{itemize}
The overall training objective comprises four components: the autoregressive text generation loss, the mask prediction loss, and the proposed HRSC and SCAD losses. All experiments are conducted on NVIDIA A100 GPUs, with additional implementation details provided in the Appendix.

\noindent\textbf{Evaluation Metrics.}  
Following prior studies~\cite{liu2024rotated, yuan2024rrsis}, we employ overall Intersection over Union (oIoU) and mean Intersection over Union (mIoU) for evaluation.

\begin{table}[!t]
\centering
\caption{
Zero-shot evaluation of representative methods on GeoScaleSeg-Bench.
}
\label{tab:GeoScaleSeg-Bench_zero_shot}

\footnotesize
% \setlength{\tabcolsep}{4pt}
% \renewcommand{\arraystretch}{0.9}

%\resizebox{\linewidth}{!}{
\begin{tabular}{lccc}

\toprule
Method
& Venue 
& mIoU 
& oIoU \\
\midrule   
\multicolumn{3}{l}{\textcolor{gray}{\textit{Open-Vocabulary Segmentation Models}}} \\
SegEarth-OV~\cite{li2025segearthov}   & CVPR'25 & 32.1 & 41.6 \\
SkySense-O~\cite{zhu2025skysense}    & CVPR'25 & 50.9 & 62.8 \\
SegEarth-OV3~\cite{li2025segearthOV3}& arXiv'25 & 43.4 & 49.6 \\
ConInfer~\cite{Chen_2026_CVPR}       & CVPR'26 & 35.5 & 42.5 \\
\multicolumn{4}{l}{\textcolor{gray}{\textit{General-Purpose Instruction-Driven Segmentation Models}}} \\
LISA~\cite{lai2024lisa}              & CVPR'24 & 30.9 & 40.9 \\
PixelLM~\cite{ren2024pixellm}        & CVPR'24 & 18.7 & 28.4 \\
PSALM~\cite{zhang2024psalm}          & ECCV'24 & 23.0 & 27.7 \\
\multicolumn{4}{l}{\textcolor{gray}{\textit{    Remote Sensing Instruction-Driven Segmentation Models}}} \\
GeoPix~\cite{ou2025geopix}           & GRSM'25  & 11.4 & 15.8 \\
% GeoPixel~\cite{shabbir2025geopixel}  & 0.0  & 0.0  & 0.0 \\
EarthMind~\cite{shu2026earthmind}    & arXiv'25 & 31.2 & 40.4 \\
SegEarth-R2~\cite{xin2026segearth}   & CVPR'26 & 11.9 & 17.7 \\
UniGeoSeg~\cite{ni2026unigeoseg}     & CVPR'26 & 35.5 & 38.8 \\
% \midrule
% \textbf{GeoSCoRe (Ours)}
%               & -- & -- & -- \\
\bottomrule
\end{tabular}
\vspace{-8pt}
\end{table}
\subsection{Main Results}

\noindent\textbf{Results on GeoScaleSeg-Bench.} To comprehensively assess cross-resolution generalization capabilities, we first assess representative open-vocabulary~\cite{li2025segearthov, zhu2025skysense, li2025segearthOV3,Chen_2026_CVPR} and instruction-driven segmentation models~\cite{lai2024lisa,ren2024pixellm,zhang2024psalm,ou2025geopix,shu2026earthmind,xin2026segearth,ni2026unigeoseg} on the GeoScaleSeg-Bench. As shown in Table~\ref{tab:GeoScaleSeg-Bench_zero_shot}, all baselines are evaluated under a strict zero-shot protocol, utilizing their original pre-trained weights. While SkySense-O outperforms other baselines, its relative superiority largely stems from the massive-scale Swinv2-H backbone~\cite{liu2021swinv2}, which inherently confers robust scene generalization. In contrast, the remaining models exhibit severe degradation (e.g., the remote-sensing-tailored GeoPix plummets to a mere 11.4\%). This underscores that existing methods struggle to overcome the pixel distortions and scale deviations induced by varying GSDs, further validating the necessity of our proposed framework.

% \begin{table}[t]
% \centering
% \caption{
% Zero-shot evaluation of representative methods on GeoScaleSeg-Bench.
% }
% \label{tab:GeoScaleSeg-Bench_zero_shot}

% \footnotesize
% % \setlength{\tabcolsep}{4pt}
% % \renewcommand{\arraystretch}{0.9}

% %\resizebox{\linewidth}{!}{
% \begin{tabular}{lccc}

% \toprule
% Method
% & Venue 
% & mIoU 
% & oIoU \\
% \midrule   
% \multicolumn{3}{l}{\textcolor{gray}{\textit{Open-Vocabulary Segmentation Models}}} \\
% SegEarth-OV~\cite{li2025segearthov}   & CVPR'25 & 32.1 & 41.6 \\
% SkySense-O~\cite{zhu2025skysense}    & CVPR'25 & 50.9 & 62.8 \\
% SegEarth-OV3~\cite{li2025segearthOV3}& arXiv'25 & 43.4 & 49.6 \\
% ConInfer~\cite{Chen_2026_CVPR}       & CVPR'26 & 35.5 & 42.5 \\
% \multicolumn{4}{l}{\textcolor{gray}{\textit{General-Purpose Instruction-Driven Segmentation Models}}} \\
% LISA~\cite{lai2024lisa}              & CVPR'24 & 30.9 & 40.9 \\
% PixelLM~\cite{ren2024pixellm}        & CVPR'24 & 18.7 & 28.4 \\
% PSALM~\cite{zhang2024psalm}          & ECCV'24 & 23.0 & 27.7 \\
% \multicolumn{4}{l}{\textcolor{gray}{\textit{    Remote Sensing Instruction-Driven Segmentation Models}}} \\
% GeoPix~\cite{ou2025geopix}           & GRSM'25  & 11.4 & 15.8 \\
% % GeoPixel~\cite{shabbir2025geopixel}  & 0.0  & 0.0  & 0.0 \\
% EarthMind~\cite{shu2026earthmind}    & arXiv'25 & 31.2 & 40.4 \\
% SegEarth-R2~\cite{xin2026segearth}   & CVPR'26 & 11.9 & 17.7 \\
% UniGeoSeg~\cite{ni2026unigeoseg}     & CVPR'26 & 35.5 & 38.8 \\
% % \midrule
% % \textbf{GeoSCoRe (Ours)}
% %               & -- & -- & -- \\
% \bottomrule
% \end{tabular}
% %}
% \end{table}

\begin{table*}[!t]
\centering
\caption{
Comparison of different instruction-driven segmentation methods on GeoScaleSeg-Bench across different Ground Sampling Distance (GSD) ranges.
All methods are fine-tuned on GeoScaleSeg-1M.
The four intermediate columns report performance under different GSD intervals, while mIoU and oIoU denote the overall segmentation performance.
All metrics are reported in percentages (\%).
The best and second-best results are highlighted in \textbf{bold} and \underline{underlined}, respectively.
}
\label{tab:main_comparison}

\footnotesize

\begin{tabular}{lccccccc}
\toprule
\multirow{2}{*}{Method}
& \multirow{2}{*}{Params}
& \multicolumn{4}{c}{GSD}
& \multirow{2}{*}{mIoU}
& \multirow{2}{*}{oIoU} \\
\cmidrule(lr){3-6}
& & $[0.01, 0.1)$ & $[0.1, 1)$ & $[1, 10)$ & $[10, +\infty)$ & \\
\midrule

\multicolumn{8}{l}{\textcolor{gray}{\textit{General-Purpose Instruction-Driven Segmentation Models}}} \\
LISA \cite{lai2024lisa}        & 7.0 B & 55.8 & 46.4 & 55.6 & 39.2 & 46.8 & 61.6 \\
PixelLM \cite{ren2024pixellm}    & 7.0 B & 65.3 & 52.0 & 57.1 & 48.2 & 52.9 & 68.1 \\
PSALM  \cite{zhang2024psalm}     & 7.0 B & 62.8 & 47.5 & 53.5 & 44.2 & 49.8 & 59.3 \\

\addlinespace[4pt]
\multicolumn{8}{l}{\textcolor{gray}{\textit{Remote Sensing Instruction-Driven Segmentation Models}}} \\
% GeoPixel    & 7.0 B & 60.1  & 35.7 & 10.9 & 35.6  & 54.6 & 67.2 \\
EarthMind \cite{shu2026earthmind}  & 4.0 B & 65.7  & 51.5 & 60.7  & 44.1 & 53.3 & 66.5 \\
SegEarth-R2 \cite{xin2026segearth} & 4.0 B & 61.8  & 45.8 & 48.8  & 37.5 & 44.5 & 50.8 \\
UniGeoSeg \cite{ni2026unigeoseg}  & 2.0 B & \underline{75.6}  & \underline{61.4} & \underline{61.2}  & \underline{51.0} & \underline{61.7} & \underline{72.6} \\

\midrule
GeoScaleSeg (Ours) & \textbf{2.0 B} & 
\textbf{80.3} & \textbf{66.1} & \textbf{69.8} & \textbf{57.8}& \textbf{67.3}& \textbf{78.1} \\
\bottomrule
\end{tabular}
\end{table*}

To further examine whether supervised fine-tuning can mitigate the performance degradation observed under zero-shot evaluation, we fully fine-tune the instruction-driven segmentation models that achieve competitive zero-shot performance in Table~\ref{tab:GeoScaleSeg-Bench_zero_shot} on the GeoScaleSeg-1M dataset. The results are reported in Table~\ref{tab:main_comparison}. Although supervised fine-tuning substantially improves the cross-GSD segmentation performance of these baselines, conventional mask supervision alone remains insufficient to address the semantic ambiguity and boundary degradation caused by substantial GSD variations. In contrast, GeoScaleSeg achieves the best performance across all four GSD intervals, outperforming the second-best method, UniGeoSeg~\cite{ni2026unigeoseg}, by 4.7, 4.7, 8.6, and 6.8 percentage points, respectively. Notably, the improvements are particularly pronounced at larger GSDs, highlighting the effectiveness of HRSC and SCAD in mitigating resolution-induced degradation. Despite using only 2B parameters, GeoScaleSeg achieves 67.3\% mIoU and 78.1\% oIoU, surpassing UniGeoSeg by 5.6 and 5.5 percentage points, respectively, and outperforming SegEarth-R2~\cite{xin2026segearth} by 22.8 percentage points in mIoU. These results highlight the effectiveness of explicit scale-consistency modeling for cross-GSD segmentation beyond conventional supervised fine-tuning.

\noindent\textbf{Zero-Shot Evaluation Results.}
To assess the generalization of GeoScaleSeg beyond the training data distribution, we evaluate its zero-shot segmentation performance on the unseen Dense Labeling Remote Sensing Dataset (DLRSD)~\cite{rs10060964} and Zurich Summer~\cite{volpi2015semantic}. For a fair comparison, we directly use the model checkpoints obtained from the preceding instruction-tuning experiments without any additional training. As shown in Table~\ref{tab:zero_shot_unseen}, GeoScaleSeg consistently achieves the best performance, demonstrating strong generalization to unseen remote sensing datasets.
\begin{table}[t]
\centering
\footnotesize
\caption{Zero-shot generalization on unseen benchmarks (\%). The best results are highlighted in \textbf{bold}.}
\label{tab:zero_shot_unseen}
\begin{tabular}{lcccc}
\toprule
\multirow{2}{*}{Method}
& \multicolumn{2}{c}{DLRSD~\cite{rs10060964}}
& \multicolumn{2}{c}{Zurich Summer~\cite{volpi2015semantic}} \\
\cmidrule(lr){2-3}
\cmidrule(lr){4-5}
& mIoU & oIoU & mIoU & oIoU \\
\midrule
EarthMind  \cite{shu2026earthmind}     & 30.1 & 44.6 & 44.2 & 51.6 \\
UniGeoSeg  \cite{ni2026unigeoseg}     & 50.4 & 59.7 & 47.5 & 55.1 \\
\midrule
GeoScaleSeg (Ours) & \textbf{54.3} & \textbf{62.9} & \textbf{51.1} & \textbf{57.8} \\
\bottomrule
\end{tabular}
\end{table}

\noindent\textbf{Task Adaptability Evaluation.}
Beyond cross-resolution and cross-dataset generalization, we investigate the adaptability of GeoScaleSeg to diverse segmentation tasks. We train GeoScaleSeg on UniGeoSeg and evaluate it on GeoSeg-Bench~\cite{ni2026unigeoseg} following UniGeoSeg's evaluation protocol, covering interactive, referring, and reasoning segmentation tasks. As shown in Table~\ref{tab:Task_Transferability}, GeoScaleSeg achieves the best performance on referring and reasoning segmentation. Notably, it outperforms UniGeoSeg on reasoning segmentation by 10.2 and 9.3 percentage points in cIoU and gIoU, respectively, while achieving improvements of 2.2 and 0.7 points on referring segmentation. Although GeoScaleSeg trails UniGeoSeg on interactive segmentation, this task relies on point- or box-based spatial prompts that differ substantially from conventional language instructions. Overall, these results demonstrate the strong cross-task transferability of GeoScaleSeg, particularly for language-driven segmentation tasks. Detailed results are provided in the Appendix.

\begin{table}[t]
\centering
\small
\caption{Transferability performance across diverse instruction-driven segmentation tasks on the GeoSeg-Bench~\cite{ni2026unigeoseg} (Metrics Follow \cite{ni2026unigeoseg}). The best results are highlighted in \textbf{bold}.}
\label{tab:Task_Transferability}
\resizebox{\linewidth}{!}{
\begin{tabular}{lcccccc}
\toprule
\multirow{2}{*}{Method}
& \multicolumn{2}{c}{Interactive}
& \multicolumn{2}{c}{Referring}
& \multicolumn{2}{c}{Reasoning} \\
\cmidrule(lr){2-3}
\cmidrule(lr){4-5}
\cmidrule(lr){6-7}
& cIoU & gIoU & cIoU & gIoU & cIoU & gIoU \\
\midrule
EarthMind \cite{shu2026earthmind} & 67.7 & 70.9 & 48.1 & 49.2 & 36.8 & 25.7 \\
UniGeoSeg \cite{ni2026unigeoseg} & \textbf{74.4} & \textbf{76.4} & 72.6 & 74.3 & 58.2 & 53.0 \\
\midrule
GeoScaleSeg (Ours)
& 71.4 & 70.1
& \textbf{74.8} & \textbf{75.0}
& \textbf{68.4} & \textbf{62.3} \\
\bottomrule
\end{tabular}
}
\end{table}

\begin{figure*}[!t]
    \centering
    \includegraphics[width=0.99\linewidth]{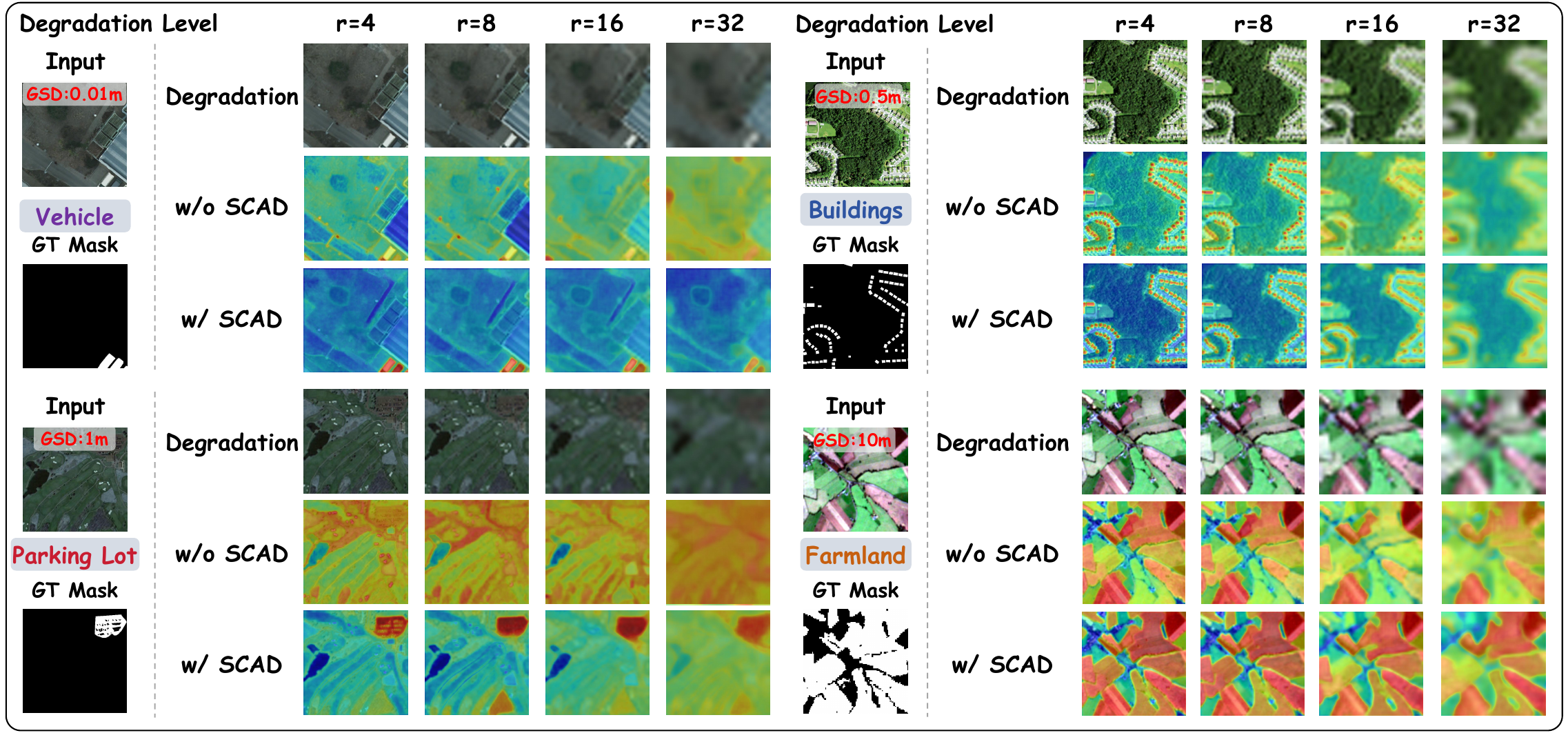}
    %\caption{Visualization of feature heatmaps under varying resolution degradation levels across different GSDs.}
    \caption{Visualization of feature heatmaps obtained by computing the semantic similarity between segmentation tokens \texttt{[SEG]} and decoder features under varying resolution degradation levels across different GSDs.}
    \label{fig:heat_map}

\end{figure*}

\subsection{Ablations}

\textbf{Effect of Loss Functions.} To systematically evaluate the individual contributions and synergistic effects of our proposed HRSC and SCAD objectives, we conduct component-wise ablation studies across four representative datasets (LoveDA, Vaihingen, iSAID, and Chesapeake), as reported in Table~\ref{tab:loss_functions}. Compared to the baseline without cross-scale consistency constraints, incorporating either HRSC or SCAD alone yields consistent performance improvements across benchmarks (e.g., +0.6\% and +0.5\% on the scale-diverse iSAID dataset, respectively), confirming the standalone effectiveness of encoder-level region-balanced alignment and decoder-level semantic-conditioned affinity distillation. Furthermore, jointly optimizing both HRSC and SCAD achieves the best performance across all four datasets, reaching 51.5\%, 75.0\%, 47.9\%, and 64.9\% (surpassing the baseline by 0.5\%--0.8\%). These results demonstrate that enforcing global cross-scale feature stability in the backbone and preserving local structural affinities in the pixel decoder are mutually complementary for robust multi-GSD segmentation.

\begin{table}[t]
\centering
\small
\caption{Ablation study on the effect of the proposed HRSC and SCAD objectives.
Segmentation performance is reported in mIoU (\%), with the best results highlighted in \textbf{bold}.
}
\label{tab:loss_functions}
\resizebox{\linewidth}{!}{
\begin{tabular}{cccccc}
\toprule
HRSC & SCAD 
& LoveDA~\cite{wang2021loveda} & VAIH~\cite{rottensteiner2012isprs} 
& iSAID~\cite{waqas2019isaid} & CHES~\cite{robinson2019large} \\
\midrule
\xmark & \xmark & 50.7 & 74.5 & 47.2 & 64.3 \\
\cmark & \xmark & 51.1 & 74.6 & 47.8 & 64.7 \\
\xmark & \cmark & 51.1 & 74.5 & 47.7 & 64.6 \\
\cmark & \cmark & \textbf{51.5} & \textbf{75.0} & \textbf{47.9} & \textbf{64.9} \\
\bottomrule
\end{tabular}
}
\vspace{2pt}
\parbox{\linewidth}{
\centering\footnotesize
\textit{Note.} VAIH: Vaihingen; CHES: Chesapeake
}
\end{table}

\subsection{Visualization} 

Figure~\ref{fig:heat_map} visualizes the degraded inputs and corresponding feature heatmaps with and without SCAD under increasing degradation levels ($r\in\{4,8,16,32\}$) across different GSDs. As degradation intensifies, the model without SCAD exhibits increasingly diffuse and less discriminative semantic responses, particularly in Parking Lot and Buildings. In contrast, SCAD produces more distinguishable regional responses in Parking Lot, better preserves building structures, and maintains more compact feature activations for vehicles. Similar improvements are observed in Farmland, where adjacent regions exhibit clearer semantic distinctions. These observations suggest that SCAD helps preserve spatially coherent and category-discriminative representations under severe resolution degradation.

\section{Conclusion}
In this work, we tackled the critical challenge of scale-induced semantic drift and performance degradation in instruction-driven remote sensing segmentation across varying GSDs. To establish a foundational data ecosystem, we introduced GeoScaleSeg-1M, comprising one million image-mask-instruction triplets spanning a wide GSD range, alongside a rigorous multi-level evaluation benchmark, GeoScaleSeg-Bench. Furthermore, we proposed the GeoScaleSeg framework, which integrates the HRSC and SCAD modules to jointly enforce cross-scale visual representation stability and instruction-guided local structure preservation. Comprehensive evaluations demonstrate that GeoScaleSeg effectively overcomes the bottlenecks of existing architectures, setting a new state-of-the-art on GeoScaleSeg-Bench while exhibiting superior generalization and robustness across diverse geospatial scenarios.

% \FloatBarrier
{
    \small
    \bibliographystyle{ieeenat_fullname}
    \bibliography{main}

@String(CVPR= {IEEE Conf. Comput. Vis. Pattern Recog.})

@String(CVPRW= {IEEE Conf. Comput. Vis. Pattern Recog. Worksh.})

@String(CVPR  = {CVPR})

@String(CVPRW= {CVPRW})

@article{alotaibi2024artificial,
  title={Artificial intelligence in environmental monitoring: in-depth analysis},
  author={Alotaibi, Emran and Nassif, Nadia},
  journal={Discover Artificial Intelligence},
  volume={4},
  number={1},
  pages={84},
  year={2024},
  publisher={Springer}
}

@article{Shin2022ReviewMO,
  title={Review: Monitoring of land cover changes and plant phenology by remote‐sensing in East Asia},
  author={Na-Gai Shin and Taku M. Saitoh and Yayoi Takeuchi and Tomoaki Miura and Masahiro Aiba and Hiroko Kurokawa and Yusuke Onoda and Kazuhito Ichii and Kenlo Nishida Nasahara and Rikie Suzuki and Tohru Nakashizuka and Hiroyuki Muraoka},
  journal={Ecological Research},
  year={2022},
}

@article{WELLMANN2020103921,
title = {Remote sensing in urban planning: Contributions towards ecologically sound policies?},
journal = {Landscape and Urban Planning},
volume = {204},
pages = {103921},
year = {2020},
issn = {0169-2046},
doi = {https://doi.org/10.1016/j.landurbplan.2020.103921},
author = {Thilo Wellmann and Angela Lausch and Erik Andersson and Sonja Knapp and Chiara Cortinovis and Jessica Jache and Sebastian Scheuer and Peleg Kremer and André Mascarenhas and Roland Kraemer and Annegret Haase and Franz Schug and Dagmar Haase},
}

@article{li2024deep,
  title={Deep learning for urban land use category classification: A review and experimental assessment},
  author={Li, Ziming and Chen, Bin and Wu, Shengbiao and Su, Mo and Chen, Jing M and Xu, Bing},
  journal={Remote Sensing of Environment},
  volume={311},
  pages={114290},
  year={2024},
  publisher={Elsevier}
}

@article{si2026spex,
  title={SPEX: a vision-language model for land cover extraction on spectral remote sensing images},
  author={Si, Dongchen and Wang, Di and Gao, Erzhong and Qin, Xiaolei and Zhao, Liu and Zhang, Jing and Xu, Minqiang and Zhan, Jianbo and Wang, Jianshe and Liu, Lin and others},
  journal={IEEE Transactions on Geoscience and Remote Sensing},
  year={2026},
  publisher={IEEE}
}

@inproceedings{soni2025earthdial,
  title={Earthdial: Turning multi-sensory earth observations to interactive dialogues},
  author={Soni, Sagar and Dudhane, Akshay and Debary, Hiyam and Fiaz, Mustansar and Munir, Muhammad Akhtar and Danish, Muhammad Sohail and Fraccaro, Paolo and Watson, Campbell D and Klein, Levente J and Khan, Fahad Shahbaz and others},
  booktitle={2025 IEEE/CVF Conference on Computer Vision and Pattern Recognition (CVPR)},
  pages={14303--14313},
  year={2025},
  organization={IEEE}
}

@inproceedings{kuckreja2024geochat,
  title={Geochat: Grounded large vision-language model for remote sensing},
  author={Kuckreja, Kartik and Danish, Muhammad Sohail and Naseer, Muzammal and Das, Abhijit and Khan, Salman and Khan, Fahad Shahbaz},
  booktitle={2024 IEEE/CVF Conference on Computer Vision and Pattern Recognition (CVPR)},
  pages={27831--27840},
  year={2024},
  organization={IEEE}
}

@inproceedings{lai2024lisa,
  title={Lisa: Reasoning segmentation via large language model},
  author={Lai, Xin and Tian, Zhuotao and Chen, Yukang and Li, Yanwei and Yuan, Yuhui and Liu, Shu and Jia, Jiaya},
  booktitle={2024 IEEE/CVF Conference on Computer Vision and Pattern Recognition (CVPR)},
  pages={9579--9589},
  year={2024},
  organization={IEEE}
}

@inproceedings{ren2024pixellm,
  title={Pixellm: Pixel reasoning with large multimodal model},
  author={Ren, Zhongwei and Huang, Zhicheng and Wei, Yunchao and Zhao, Yao and Fu, Dongmei and Feng, Jiashi and Jin, Xiaojie},
  booktitle={2024 IEEE/CVF Conference on Computer Vision and Pattern Recognition (CVPR)},
  pages={26364--26373},
  year={2024},
  organization={IEEE}
}

@inproceedings{zhang2024psalm,
  title={Psalm: Pixelwise segmentation with large multi-modal model},
  author={Zhang, Zheng and Ma, Yeyao and Zhang, Enming and Bai, Xiang},
  booktitle={European Conference on Computer Vision},
  pages={74--91},
  year={2024},
  organization={Springer}
}

@inproceedings{xia2024gsva,
  title={Gsva: Generalized segmentation via multimodal large language models},
  author={Xia, Zhuofan and Han, Dongchen and Han, Yizeng and Pan, Xuran and Song, Shiji and Huang, Gao},
  booktitle={2024 IEEE/CVF Conference on Computer Vision and Pattern Recognition (CVPR)},
  pages={3858--3869},
  year={2024},
  organization={IEEE}
}

@inproceedings{rasheed2024glamm,
  title={Glamm: Pixel grounding large multimodal model},
  author={Rasheed, Hanoona and Maaz, Muhammad and Shaji, Sahal and Shaker, Abdelrahman and Khan, Salman and Cholakkal, Hisham and Anwer, Rao M and Xing, Eric and Yang, Ming-Hsuan and Khan, Fahad S},
  booktitle={2024 IEEE/CVF Conference on Computer Vision and Pattern Recognition (CVPR)},
  pages={13009--13018},
  year={2024},
  organization={IEEE}
}

@inproceedings{
shabbir2025geopixel,
title={GeoPixel: Pixel Grounding Large Multimodal Model in Remote Sensing},
author={Akashah Shabbir and Mohammed Zumri and Mohammed Bennamoun and Fahad Shahbaz Khan and Salman Khan},
booktitle={Forty-second International Conference on Machine Learning},
year={2025},
articleno = {2145},
numpages = {17},
location = {Vancouver, Canada},
series = {ICML'25}
}

@misc{
shu2026earthmind,
title={EarthMind: Leveraging Cross-Sensor Data for Advanced Earth Observation Interpretation with a Unified Multimodal {LLM}},
author={Yan Shu and Bin Ren and Zhitong Xiong and Danda Pani Paudel and Luc Van Gool and Beg{\"u}m Demir and Nicu Sebe and Paolo Rota},
year={2026},
}

@inproceedings{xin2026segearth,
  title={Segearth-r2: Towards comprehensive language-guided segmentation for remote sensing images},
  author={Xin, Zepeng and Li, Kaiyu and Chen, Luodi and Li, Wanchen and Yuchen, Xiao and Qiao, Hui and Zhang, Weizhan and Meng, Deyu and Cao, Xiangyong},
  booktitle={Proceedings of the IEEE/CVF Conference on Computer Vision and Pattern Recognition},
  pages={13199--13210},
  year={2026}
}

@inproceedings{ni2026unigeoseg,
  title={Unigeoseg: Towards unified open-world segmentation for geospatial scenes},
  author={Ni, Shuo and Wang, Di and Chen, He and Guo, Haonan and Zhang, Ning and Zhang, Jing},
  booktitle={Proceedings of the IEEE/CVF Conference on Computer Vision and Pattern Recognition},
  pages={34865--34876},
  year={2026}
}

@article{wang2026disasterm3,
  title={Disasterm3: A remote sensing vision-language dataset for disaster damage assessment and response},
  author={Wang, Junjue and Xuan, Weihao and Qi, Heli and Liu, Zhihao and Liu, Kunyi and Wu, Yuhan and Chen, Hongruixuan and Song, Jian and Xia, Junshi and Zheng, Zhuo and others},
  journal={Advances in Neural Information Processing Systems},
  volume={38},
  year={2026}
}

@article{boroujeni2025toward,
  title={Toward AI-driven fire imagery: Attributes, challenges, comparisons, and the promise of VLMs and LLMs},
  author={Boroujeni, Sayed Pedram Haeri and Mehrabi, Niloufar and Afghah, Fatemeh and McGrath, Connor Peter and Bhatkar, Danish and Biradar, Mithilesh Anil and Razi, Abolfazl},
  journal={Machine Learning with Applications},
  pages={100763},
  year={2025},
  publisher={Elsevier}
}

@inproceedings{muhtar2024lhrs,
  title={Lhrs-bot: Empowering remote sensing with vgi-enhanced large multimodal language model},
  author={Muhtar, Dilxat and Li, Zhenshi and Gu, Feng and Zhang, Xueliang and Xiao, Pengfeng},
  booktitle={European Conference on Computer Vision},
  pages={440--457},
  year={2024},
  organization={Springer}
}

@article{zhang2024earthgpt,
  title={EarthGPT: A universal multimodal large language model for multisensor image comprehension in remote sensing domain},
  author={Zhang, Wei and Cai, Miaoxin and Zhang, Tong and Zhuang, Yin and Mao, Xuerui},
  journal={IEEE Transactions on Geoscience and Remote Sensing},
  volume={62},
  pages={1--20},
  year={2024},
  publisher={IEEE}
}

@inproceedings{li2025segearthov,
  title={Segearth-ov: Towards training-free open-vocabulary segmentation for remote sensing images},
  author={Li, Kaiyu and Liu, Ruixun and Cao, Xiangyong and Bai, Xueru and Zhou, Feng and Meng, Deyu and Wang, Zhi},
  booktitle={2025 IEEE/CVF Conference on Computer Vision and Pattern Recognition (CVPR)},
  pages={10545--10556},
  year={2025},
  organization={IEEE}
}

@inproceedings{zhu2025skysense,
  title={Skysense-o: Towards open-world remote sensing interpretation with vision-centric visual-language modeling},
  author={Zhu, Qi and Lao, Jiangwei and Ji, Deyi and Luo, Junwei and Wu, Kang and Zhang, Yingying and Ru, Lixiang and Wang, Jian and Chen, Jingdong and Yang, Ming and others},
  booktitle={2025 IEEE/CVF Conference on Computer Vision and Pattern Recognition (CVPR)},
  pages={14733--14744},
  year={2025},
  organization={IEEE}
}

@article{li2025segearthOV3,
  title={SegEarth-OV3: Exploring SAM 3 for open-vocabulary semantic segmentation in remote sensing images},
  author={Li, Kaiyu and Zhang, Shengqi and Wang, Yujie and Deng, Yupeng and Wang, Zhi and Meng, Deyu and Cao, Xiangyong},
  journal={arXiv preprint arXiv:2512.08730},
  year={2025}
}

@InProceedings{Chen_2026_CVPR,
    author    = {Chen, Wenyang and Hu, Zhanxuan and Zhang, Yaping and Ning, Hailong and Tai, Yonghang},
    title     = {ConInfer: Context-Aware Inference for Training-Free Open-Vocabulary Remote Sensing Segmentation},
    booktitle = {Proceedings of the IEEE/CVF Conference on Computer Vision and Pattern Recognition (CVPR) Findings},
    month     = {June},
    year      = {2026},
    pages     = {7408-7418}
}

@article{ou2025geopix,
  title={GeoPix: A multimodal large language model for pixel-level image understanding in remote sensing},
  author={Ou, Ruizhe and Hu, Yuan and Zhang, Fan and Chen, Jiaxin and Liu, Yu},
  journal={IEEE Geoscience and Remote Sensing Magazine},
  volume={13},
  number={3},
  pages={324--337},
  year={2025},
  publisher={IEEE}
}

@article{hu2025rsgpt,
  title={Rsgpt: A remote sensing vision language model and benchmark},
  author={Hu, Yuan and Yuan, Jianlong and Wen, Congcong and Lu, Xiaonan and Liu, Yu and Li, Xiang},
  journal={ISPRS Journal of Photogrammetry and Remote Sensing},
  volume={224},
  pages={272--286},
  year={2025},
  publisher={Elsevier}
}

@article{zhu2025internvl3,
  title={Internvl3: Exploring advanced training and test-time recipes for open-source multimodal models},
  author={Zhu, Jinguo and Wang, Weiyun and Chen, Zhe and Liu, Zhaoyang and Ye, Shenglong and Gu, Lixin and Tian, Hao and Duan, Yuchen and Su, Weijie and Shao, Jie and others},
  journal={arXiv preprint arXiv:2504.10479},
  year={2025}
}

@article{hurst2024gpt,
  title={Gpt-4o system card},
  author={Hurst, Aaron and Lerer, Adam and Goucher, Adam P and Perelman, Adam and Ramesh, Aditya and Clark, Aidan and Ostrow, AJ and Welihinda, Akila and Hayes, Alan and Radford, Alec and others},
  journal={arXiv preprint arXiv:2410.21276},
  year={2024}
}

@misc{bai2025qwen25vltechnicalreport,
      title={Qwen2.5-VL Technical Report}, 
      author={Shuai Bai and Keqin Chen and Xuejing Liu and Jialin Wang and Wenbin Ge and Sibo Song and Kai Dang and Peng Wang and Shijie Wang and Jun Tang and Humen Zhong and Yuanzhi Zhu and Mingkun Yang and Zhaohai Li and Jianqiang Wan and Pengfei Wang and Wei Ding and Zheren Fu and Yiheng Xu and Jiabo Ye and Xi Zhang and Tianbao Xie and Zesen Cheng and Hang Zhang and Zhibo Yang and Haiyang Xu and Junyang Lin},
      year={2025},
      eprint={2502.13923},
      howpublished={arXiv preprint arXiv:2502.13923},
      archivePrefix={arXiv},
      primaryClass={cs.CV}, 
}

@misc{bai2025interns1scientificmultimodalfoundation,
      title={Intern-S1: A Scientific Multimodal Foundation Model},
      author={Lei Bai and Zhongrui Cai and Maosong Cao and Weihan Cao and Chiyu Chen and Haojiong Chen and Kai Chen and Pengcheng Chen and Ying Chen and Yongkang Chen and Yu Cheng and Yu Cheng and Pei Chu and Tao Chu and Erfei Cui and Ganqu Cui and Long Cui and Ziyun Cui and Nianchen Deng and Ning Ding and Nanqin Dong and Peijie Dong and Shihan Dou and Sinan Du and Haodong Duan and Caihua Fan and Ben Gao and Changjiang Gao and Jianfei Gao and Songyang Gao and Yang Gao and Zhangwei Gao and Jiaye Ge and Qiming Ge and Lixin Gu and Yuzhe Gu and Aijia Guo and Qipeng Guo and Xu Guo and Conghui He and Junjun He and Yili Hong and Siyuan Hou and Caiyu Hu and Hanglei Hu and Jucheng Hu and Ming Hu and Zhouqi Hua and Haian Huang and Junhao Huang and Xu Huang and Zixian Huang and Zhe Jiang and Lingkai Kong and Linyang Li and Peiji Li and Pengze Li and Shuaibin Li and Tianbin Li and Wei Li and Yuqiang Li and Dahua Lin and Junyao Lin and Tianyi Lin and Zhishan Lin and Hongwei Liu and Jiangning Liu and Jiyao Liu and Junnan Liu and Kai Liu and Kaiwen Liu and Kuikun Liu and Shichun Liu and Shudong Liu and Wei Liu and Xinyao Liu and Yuhong Liu and Zhan Liu and Yinquan Lu and Haijun Lv and Hongxia Lv and Huijie Lv and Qidang Lv and Ying Lv and Chengqi Lyu and Chenglong Ma and Jianpeng Ma and Ren Ma and Runmin Ma and Runyuan Ma and Xinzhu Ma and Yichuan Ma and Zihan Ma and Sixuan Mi and Junzhi Ning and Wenchang Ning and Xinle Pang and Jiahui Peng and Runyu Peng and Yu Qiao and Jiantao Qiu and Xiaoye Qu and Yuan Qu and Yuchen Ren and Fukai Shang and Wenqi Shao and Junhao Shen and Shuaike Shen and Chunfeng Song and Demin Song and Diping Song and Chenlin Su and Weijie Su and Weigao Sun and Yu Sun and Qian Tan and Cheng Tang and Huanze Tang and Kexian Tang and Shixiang Tang and Jian Tong and Aoran Wang and Bin Wang and Dong Wang and Lintao Wang and Rui Wang and Weiyun Wang and Wenhai Wang and Yi Wang and Ziyi Wang and Ling-I Wu and Wen Wu and Yue Wu and Zijian Wu and Linchen Xiao and Shuhao Xing and Chao Xu and Huihui Xu and Jun Xu and Ruiliang Xu and Wanghan Xu and GanLin Yang and Yuming Yang and Haochen Ye and Jin Ye and Shenglong Ye and Jia Yu and Jiashuo Yu and Jing Yu and Fei Yuan and Bo Zhang and Chao Zhang and Chen Zhang and Hongjie Zhang and Jin Zhang and Qiaosheng Zhang and Qiuyinzhe Zhang and Songyang Zhang and Taolin Zhang and Wenlong Zhang and Wenwei Zhang and Yechen Zhang and Ziyang Zhang and Haiteng Zhao and Qian Zhao and Xiangyu Zhao and Xiangyu Zhao and Bowen Zhou and Dongzhan Zhou and Peiheng Zhou and Yuhao Zhou and Yunhua Zhou and Dongsheng Zhu and Lin Zhu and Yicheng Zou},
      year={2025},
      eprint={2508.15763},
      howpublished={arXiv preprint arXiv:2508.15763},
      archivePrefix={arXiv},
      primaryClass={cs.LG}
}

@inproceedings{robinson2019large,
  title={Large scale high-resolution land cover mapping with multi-resolution data},
  author={Robinson, Caleb and Hou, Le and Malkin, Kolya and Soobitsky, Rachel and Czawlytko, Jacob and Dilkina, Bistra and Jojic, Nebojsa},
  booktitle={CVPR},
  pages={12726--12735},
  year={2019}
}

@article{Meng2025IRSAMap,
  title   = {IRSAMap: Toward Large-Scale, High-Resolution Land Cover Map Vectorization},
  author  = {Meng, Yu and Deng, Ligao and Xi, Zhihao and Chen, Jiansheng and Chen, Jingbo and Yue, Anzhi and Liu, Diyou and Li, Kai and Wang, Chenhao and Li, Kaiyu and Deng, Yupeng and Sun, Xian},
  journal = {IEEE Transactions on Geoscience and Remote Sensing},
  year    = {2025},
  volume  = {63},
  pages   = {1--19},
  doi     = {10.1109/TGRS.2025.3600249}
}

@inproceedings{waqas2019isaid,
title={iSAID: A Large-scale Dataset for Instance Segmentation in Aerial Images},
author={Waqas Zamir, Syed and Arora, Aditya and Gupta, Akshita and Khan, Salman and Sun, Guolei and Shahbaz Khan, Fahad and Zhu, Fan and Shao, Ling and Xia, Gui-Song and Bai, Xiang},
booktitle={Proceedings of the IEEE Conference on Computer Vision and Pattern Recognition Workshops},
pages={28--37},
year={2019}
}

@inproceedings{Boguszewski2021LandCoverAI,
  title     = {LandCover.ai: Dataset for Automatic Mapping of Buildings, Woodlands, Water and Roads from Aerial Imagery},
  author    = {Boguszewski, Adrian and Batorski, Dominik and Ziemba-Jankowska, Natalia and Dziedzic, Tomasz and Zambrzycka, Anna},
  booktitle = {Proceedings of the IEEE/CVF Conference on Computer Vision and Pattern Recognition Workshops (CVPRW)},
  year      = {2021},
  pages     = {1102--1110},
  doi       = {10.1109/CVPRW53098.2021.00121}
}

@article{bahmanyar2018mslcc,
  title   = {Multisensor Earth Observation Image Classification Based on a Multimodal Latent Dirichlet Allocation Model},
  author  = {Bahmanyar, Reza and Espinoza-Molina, Daniela and Datcu, Mihai},
  journal = {IEEE Geoscience and Remote Sensing Letters},
  volume  = {15},
  number  = {3},
  pages   = {459--463},
  year    = {2018},
  doi     = {10.1109/LGRS.2018.2794511}
}

@inproceedings{Xia2023OpenEarthMap,
  title     = {OpenEarthMap: A Benchmark Dataset for Global High-Resolution Land Cover Mapping},
  author    = {Xia, Junshi and Yokoya, Naoto and Adriano, Bruno and Broni-Bediako, Clifford},
  booktitle = {Proceedings of the IEEE/CVF Winter Conference on Applications of Computer Vision (WACV)},
  year      = {2023},
  pages     = {6243--6253},
  doi       = {10.1109/WACV56688.2023.00619}
}

@article{Xia2025OpenEarthMapSAR,
  title   = {OpenEarthMap-SAR: A Benchmark Synthetic Aperture Radar Dataset for Global High-Resolution Land Cover Mapping [Software and Data Sets]},
  author  = {Xia, Junshi and Chen, Hongruixuan and Broni-Bediako, Clifford and Wei, Yimin and Song, Jian and Yokoya, Naoto},
  journal = {IEEE Geoscience and Remote Sensing Magazine},
  year    = {2025},
  volume  = {13},
  number  = {4},
  pages   = {476--487},
  doi     = {10.1109/MGRS.2025.3599512}
}

@article{ZHANG2024ASANet,
  title={ASANet: Asymmetric Semantic Aligning Network for RGB and SAR Image Land Cover Classification},
  author={Zhang, Pan and Peng, Baochai and Lu, Chaoran and Huang, Quanjin and Liu, Dongsheng},
  journal={ISPRS Journal of Photogrammetry and Remote Sensing},
  volume={218},
  pages={574--587},
  year={2024},
  doi={10.1016/j.isprsjprs.2024.09.025}
}

@misc{vanetten2019spacenet,
      title        = {SpaceNet: A Remote Sensing Dataset and Challenge Series},
      author       = {Van Etten, Adam and Lindenbaum, Dave and Bacastow, Todd M.},
      year         = {2019},
      eprint       = {1807.01232},
      howpublished={arXiv preprint arXiv:1807.01232},
      archivePrefix= {arXiv},
      primaryClass = {cs.CV},
}

@article{LYU2020108,
	author = "Ye Lyu and George Vosselman and Gui-Song Xia and Alper Yilmaz and Michael Ying Yang",
	title = "UAVid: A semantic segmentation dataset for UAV imagery",
	journal = "ISPRS Journal of Photogrammetry and Remote Sensing",
	volume = "165",
	pages = "108 - 119",
	year = "2020",
	issn = "0924-2716",
}

@inproceedings{chen2018large,
  title={Large-scale structure from motion with semantic constraints of aerial images},
  author={Chen, Yu and Wang, Yao and Lu, Peng and Chen, Yisong and Wang, Guoping},
  booktitle={Chinese Conference on Pattern Recognition and Computer Vision (PRCV)},
  pages={347--359},
  year={2018},
  organization={Springer}
}

@article{cai2025vdd,
  title={Vdd: Varied drone dataset for semantic segmentation},
  author={Cai, Wenxiao and Jin, Ke and Hou, Jinyan and Guo, Cong and Wu, Letian and Yang, Wankou},
  journal={Journal of Visual Communication and Image Representation},
  volume={109},
  pages={104429},
  year={2025},
  publisher={Elsevier}
}

@article{wei2024mgfnet,
  title={MGFNet: An MLP-dominated gated fusion network for semantic segmentation of high-resolution multi-modal remote sensing images},
  author={Wei, Kan and Dai, Jinkun and Hong, Danfeng and Ye, Yuanxin},
  journal={International Journal of Applied Earth Observation and Geoinformation},
  volume={135},
  pages={104241},
  year={2024},
  publisher={Elsevier},
  doi={10.1016/j.jag.2024.104241}
}

@article{LI2022102638,
title = {MCANet: A joint semantic segmentation framework of optical and SAR images for land use classification},
journal = {International Journal of Applied Earth Observation and Geoinformation},
volume = {106},
pages = {102638},
year = {2022},
issn = {1569-8432},
author = {Xue Li and Guo Zhang and Hao Cui and Shasha Hou and Shunyao Wang and Xin Li and Yujia Chen and Zhijiang Li and Li Zhang}
}

@inproceedings{maggiori2017dataset,
  title={Can Semantic Labeling Methods Generalize to Any City? The Inria Aerial Image Labeling Benchmark},
  author={Maggiori, Emmanuel and Tarabalka, Yuliya and Charpiat, Guillaume and Alliez, Pierre},
  booktitle={IEEE International Geoscience and Remote Sensing Symposium (IGARSS)},
  year={2017},
  organization={IEEE}
}

@article{FBP2023,
  title={Enabling country-scale land cover mapping with meter-resolution satellite imagery},
  author={Tong, Xin-Yi and Xia, Gui-Song and Zhu, Xiao Xiang},
  journal={ISPRS Journal of Photogrammetry and Remote Sensing},
  volume={196},
  pages={178-196},
  year={2023}
}

@article{rottensteiner2012isprs,
  title={The ISPRS Benchmark on Urban Object Classification and 3D Building Reconstruction},
  author={Rottensteiner, Franz and Sohn, Gunho and Jung, Jaewook and Gerke, Markus and Baillard, Caroline and Benitez, Sebastien and Breitkopf, Uwe},
  journal={ISPRS Annals of the Photogrammetry, Remote Sensing and Spatial Information Sciences},
  volume={I-3},
  pages={293--298},
  year={2012},
  doi={10.5194/isprsannals-I-3-293-2012}
}

@inproceedings{Wang2021LoveDA,
  title     = {LoveDA: A Remote Sensing Land-Cover Dataset for Domain Adaptive Semantic Segmentation},
  author    = {Wang, Junjue and Zheng, Zhuo and Ma, Ailong and Lu, Xiaoyan and Zhong, Yanfei},
  booktitle = {Proceedings of the Neural Information Processing Systems Track on Datasets and Benchmarks},
  year      = {2021},
  publisher = {Curran Associates, Inc.},
}

@article{shi2023globe230k,
  title={Globe230k: A benchmark dense-pixel annotation dataset for global land cover mapping},
  author={Shi, Qian and He, Da and Liu, Zhengyu and Liu, Xiaoping and Xue, Jingqian},
  journal={Journal of Remote Sensing},
  volume={3},
  pages={0078},
  year={2023},
  publisher={AAAS}
}

@article{garioud2023flair,
  title={FLAIR: a country-scale land cover semantic segmentation dataset from multi-source optical imagery},
  author={Garioud, Anatol and Gonthier, Nicolas and Landrieu, Loic and De Wit, Apolline and Valette, Marion and Poup{\'e}e, Marc and Giordano, S{\'e}bastien and others},
  journal={NeurIPS},
  volume={36},
  pages={16456--16482},
  year={2023}
}

@inproceedings{Clasen2025reBen,
  title     = {reBen: Refined BigEarthNet Dataset for Remote Sensing Image Analysis},
  author    = {Clasen, Kai Norman and Hackel, Leonard and Burgert, Tom and Sumbul, Gencer and Demir, Beg{\"u}m and Markl, Volker},
  booktitle = {Proceedings of the IEEE International Geoscience and Remote Sensing Symposium (IGARSS)},
  year      = {2025},
  pages     = {1264--1268},
  doi       = {10.1109/IGARSS55030.2025.11242834}
}

@inproceedings{liu2021swinv2,
  title={Swin Transformer V2: Scaling Up Capacity and Resolution}, 
  author={Ze Liu and Han Hu and Yutong Lin and Zhuliang Yao and Zhenda Xie and Yixuan Wei and Jia Ning and Yue Cao and Zheng Zhang and Li Dong and Furu Wei and Baining Guo},
  booktitle={International Conference on Computer Vision and Pattern Recognition (CVPR)},
  year={2022}
}

@misc{qwen3technicalreport,
      title={Qwen3 Technical Report}, 
      author={Qwen Team},
      year={2025},
      eprint={2505.09388},
      archivePrefix={arXiv},
      primaryClass={cs.CL},
}

@inproceedings{cheng2022masked,
  title={Masked-attention mask transformer for universal image segmentation},
  author={Cheng, Bowen and Misra, Ishan and Schwing, Alexander G and Kirillov, Alexander and Girdhar, Rohit},
  booktitle={2022 IEEE/CVF Conference on Computer Vision and Pattern Recognition (CVPR)},
  pages={1280--1289},
  year={2022},
  organization={IEEE}
}

@inproceedings{liu2024rotated,
  title={Rotated multi-scale interaction network for referring remote sensing image segmentation},
  author={Liu, Sihan and Ma, Yiwei and Zhang, Xiaoqing and Wang, Haowei and Ji, Jiayi and Sun, Xiaoshuai and Ji, Rongrong},
  booktitle={2024 IEEE/CVF Conference on Computer Vision and Pattern Recognition (CVPR)},
  pages={26648--26658},
  year={2024},
  organization={IEEE}
}

@Article{rs10060964,
AUTHOR = {Shao, Zhenfeng and Yang, Ke and Zhou, Weixun},
TITLE = {Performance Evaluation of Single-Label and Multi-Label Remote Sensing Image Retrieval Using a Dense Labeling Dataset},
JOURNAL = {Remote Sensing},
VOLUME = {10},
YEAR = {2018},
NUMBER = {6},
ARTICLE-NUMBER = {964},
ISSN = {2072-4292},
DOI = {10.3390/rs10060964}
}

@article{yuan2026sa2va,
  title={Sa2VA: Marrying SAM2 with MLLM for dense grounded understanding of images and videos},
  author={Yuan, Haobo and Li, Xiangtai and Zhang, Tao and Sun, Yueyi and Huang, Zilong and Xu, Shilin and Ji, Shunping and Tong, Yunhai and Qi, Lu and Feng, Jiashi and others},
  journal={IEEE Transactions on Pattern Analysis and Machine Intelligence},
  year={2026},
  publisher={IEEE}
}

@inproceedings{ravi2025sam,
  title={Sam 2: Segment anything in images and videos},
  author={Ravi, Nikhila and Gabeur, Valentin and Hu, Yuan-Ting and Hu, Ronghang and Ryali, Chaitanya and Ma, Tengyu and Khedr, Haitham and R{\"a}dle, Roman and Rolland, Chloe and Gustafson, Laura and others},
  booktitle={International Conference on Learning Representations},
  volume={2025},
  pages={28085--28128},
  year={2025}
}

@inproceedings{zhou2026samtok,
  title={Samtok: Representing any mask with two words},
  author={Zhou, Yikang and Zhang, Tao and Gong, Dengxian and Wu, Yuanzheng and Tian, Ye and Wang, Haochen and Yuan, Haobo and Wang, Jiacong and Qi, Lu and Fei, Hao and others},
  booktitle={Proceedings of the IEEE/CVF Conference on Computer Vision and Pattern Recognition},
  pages={37852--37863},
  year={2026}
}

@inproceedings{lan2025text4seg,
  title={Text4seg: Reimagining image segmentation as text generation},
  author={Lan, Mengcheng and Chen, Chaofeng and Zhou, Yue and Xu, Jiaxing and Ke, Yiping and Wang, Xinjiang and Feng, Litong and Zhang, Wei},
  booktitle={International Conference on Learning Representations},
  volume={2025},
  pages={1634--1661},
  year={2025}
}

@article{quenum2026lisat,
  title={Lisat: Language-instructed segmentation assistant for satellite imagery},
  author={Quenum, Jerome and Hsieh, Wen-Han and Wu, Tsung-Han Patrick and Gupta, Ritwik and Darrell, Trevor and Chan, David},
  journal={Advances in Neural Information Processing Systems},
  volume={38},
  year={2026}
}

@article{zhang2026bridging,
  title={Bridging semantics and geometry: A decoupled LVLM--SAM framework for reasoning segmentation in optical remote sensing},
  author={Zhang, Xu and Ge, Junyao and Zheng, Yang and Guo, Kaitai and Liang, Jimin},
  journal={ISPRS Journal of Photogrammetry and Remote Sensing},
  volume={237},
  pages={217--235},
  year={2026},
  publisher={Elsevier}
}

@InProceedings{Shu_2026_CVPR,
    author    = {Shu, Yan and Ren, Bin and Xiong, Zhitong and Zhu, Xiao Xiang and Demir, Beg\"um and Sebe, Nicu and Rota, Paolo},
    title     = {TerraScope: Pixel-Grounded Visual Reasoning for Earth Observation},
    booktitle = {Proceedings of the IEEE/CVF Conference on Computer Vision and Pattern Recognition (CVPR)},
    month     = {June},
    year      = {2026},
    pages     = {16712-16722}
}

@article{li2025segearth,
  title={Segearth-r1: Geospatial pixel reasoning via large language model},
  author={Li, Kaiyu and Xin, Zepeng and Pang, Li and Pang, Chao and Deng, Yupeng and Yao, Jing and Xia, Guisong and Meng, Deyu and Wang, Zhi and Cao, Xiangyong},
  journal={arXiv preprint arXiv:2504.09644},
  year={2025}
}

@article{yuan2024rrsis,
  title={Rrsis: Referring remote sensing image segmentation},
  author={Yuan, Zhenghang and Mou, Lichao and Hua, Yuansheng and Zhu, Xiao Xiang},
  journal={IEEE Transactions on Geoscience and Remote Sensing},
  volume={62},
  pages={1--12},
  year={2024},
  publisher={IEEE}
}

@inproceedings{volpi2015semantic,
  title={Semantic segmentation of urban scenes by learning local class interactions},
  author={Volpi, Michele and Ferrari, Vittorio},
  booktitle={Proceedings of the IEEE Conference on Computer Vision and Pattern Recognition Workshops},
  pages={1--9},
  year={2015}
}

@article{ren2022dual,
  title={A dual-stream high resolution network: Deep fusion of GF-2 and GF-3 data for land cover classification},
  author={Ren, Bo and Ma, Shibin and Hou, Biao and Hong, Danfeng and Chanussot, Jocelyn and Wang, Jianlong and Jiao, Licheng},
  journal={International Journal of Applied Earth Observation and Geoinformation},
  volume={112},
  pages={102896},
  year={2022},
  publisher={Elsevier}
}

@inproceedings{bosch2019semantic,
  title={Semantic stereo for incidental satellite images},
  author={Bosch, Marc and Foster, Kevin and Christie, Gordon and Wang, Sean and Hager, Gregory D and Brown, Myron},
  booktitle={2019 IEEE Winter Conference on Applications of Computer Vision (WACV)},
  pages={1524--1532},
  year={2019},
  organization={IEEE}
}

@ARTICLE{HRSID_DATASET,
  author={Wei, Shunjun and Zeng, Xiangfeng and Qu, Qizhe and Wang, Mou and Su, Hao and Shi, Jun},
  journal={IEEE Access}, 
  title={HRSID: A High-Resolution SAR Images Dataset for Ship Detection and Instance Segmentation}, 
  year={2020},
  volume={8},
  number={},
  pages={120234-120254},
  doi={10.1109/ACCESS.2020.3005861}}

@article{rottensteiner2014isprs,
  title={ISPRS semantic labeling contest},
  author={Rottensteiner, Franz and Sohn, Gunho and Gerke, Markus and Wegner, Jan D},
  journal={ISPRS: Leopoldsh{\"o}he, Germany},
  volume={1},
  number={4},
  pages={4},
  year={2014}
}

@inproceedings{shermeyer2020spacenet,
  title={SpaceNet 6: Multi-sensor all weather mapping dataset},
  author={Shermeyer, Jacob and Hogan, Daniel and Brown, Jason and Van Etten, Adam and Weir, Nicholas and Pacifici, Fabio and H{\"a}nsch, Ronny and Bastidas, Alexei and Soenen, Scott and Bacastow, Todd and others},
  booktitle={2020 IEEE/CVF Conference on Computer Vision and Pattern Recognition Workshops (CVPRW)},
  pages={768--777},
  year={2020},
  organization={IEEE}
}
}
\clearpage
\maketitlesupplementary

\section{Overview} \label{sec:Overview}
\begin{itemize}

    \item Sec.~\ref{sec:dataset_construction}. Construction of GeoScaleSeg-1M and GeoScaleSeg-Bench.
    
    \item Sec.~\ref{sec:exp_details}. Additional Experimental Details
    
    \item Sec.~\ref{sec:additional_qualitative_results}. Additional Qualitative Results of GeoScaleSeg
\end{itemize}

\section{Construction of GeoScaleSeg-1M and GeoScaleSeg-Bench}
\label{sec:dataset_construction}
\subsection{Overview of the GeoScaleSeg-1M Dataset} \label{sec:appendix_datasets}
We construct \textbf{GeoScaleSeg-1M} by integrating 27 publicly available remote sensing datasets spanning diverse geographic scenes, imaging platforms, and sensor modalities. These source datasets span GSDs from 0.05 to 153\,m, cover a broad range of semantic categories, and provide pixel- or region-level annotations for mask supervision. The resulting GeoScaleSeg-1M covers 50 semantic categories and comprises 1,000,000 image--mask--instruction triplets constructed from 768,034 remote sensing images. Table~\ref{tab:dataset_summary} summarizes the key characteristics of all source datasets, including sensor information, GSDs, tile sizes, data volumes, and semantic category counts.

\begin{table*}[t]
\centering
\caption{Summary of the publicly available source datasets used to construct GeoScaleSeg-1M and \textbf{GeoScaleSeg-Bench}. Statistics refer to the original datasets before our preprocessing and filtering.
``--'' denotes information not reported in the cited sources. PS denotes pansharpened imagery.}
\label{tab:dataset_summary}
\footnotesize
\setlength{\tabcolsep}{4pt}
\renewcommand{\arraystretch}{1.08}
\resizebox{\textwidth}{!}{%
\begin{tabular}{l l c l l c}
\toprule
\textbf{Dataset} & \textbf{Sensor / Source} & \textbf{GSD (m)} &
\textbf{Image Size (pixels)} & \textbf{Dataset Size} &
\textbf{\#Classes} \\
\midrule

BigEarthNet v2.0~\cite{clasen2025reben} & Sentinel-2 / MSI & 10--60\,m & 20$\times$20--120$\times$120 & 549,488 & 19 \\

Chesapeake Land Cover~\cite{robinson2019large} & NAIP (RGB-NIR) + Landsat-8& 1 (NAIP); 30 (Landsat) & Variable & 732& 6 \\

DDHR~\cite{ren2022dual} & GF-3 / C-band SAR (+ GF-2 optical) & 1\,m & -- & -- & 5 \\

DFC2019~\cite{bosch2019semantic} & WorldView-3 (8-band VNIR) & 0.35 / 1.3\,m & -- & 69& 5 \\

Five-Billion-Pixels~\cite{FBP2023} & Gaofen-2 / PMS & 4\,m & 6800×7200 & 150 & 24 \\

FLAIR~\cite{garioud2023flair}         & Aerial (RGB-NIR + elevation) & 0.2 & $512\times512$ & 77,412& $19$ \\

Globe230K~\cite{shi2023globe230k} & Google Earth (RGB) & 1\,m & $512 \times 512$ & 232,819& 10 \\

HRSID~\cite{HRSID_DATASET}         & Sentinel-1B / TerraSAR-X / TanDEM-X SAR& 0.5 / 1 / 3& $800\times800$& 5,604& 1 \\

Inria Aerial Image Labeling~\cite{maggiori2017dataset} & Aerial (Orthophoto) & 0.3\,m & $5000 \times 5000$ & 360 & 2 \\

IRSAMap~\cite{meng2025irsamap} & Jilin-1 / Google Earth / Open Cities AI & 0.5\,m & $1024 \times 1024$ & 5,000 & 10 \\

ISAID~\cite{waqas2019isaid} & Google Earth / GF-2 / JL-1 / Aerial & 0.1--4.5\,m & Variable & 2,806 & 15 \\

LandCover.ai~\cite{Boguszewski2021LandCoverAI} & Aerial (RGB) & 0.25 / 0.5\,m & Variable & 41& 4 \\

LoveDA~\cite{wang2021loveda} & Google Earth (RGB) & 0.3\,m & $1024 \times 1024$ & 5,987 & 6 \\

MSLCC (Sentinel-2)~\cite{bahmanyar2018mslcc} & Sentinel-2A / MSI & 10\,m & Variable  & 2 & 4 \\

OpenEarthMap~\cite{Xia2023OpenEarthMap} & Multi-source Satellite / Airborne / UAV & 0.25--0.5\,m & -- & 5,000 & 8 \\

OpenEarthMap-SAR~\cite{xia2025openearthmapsar} & Umbra / Space / X-band SAR & 0.15--0.5\,m & $1024 \times 1024$ & 5,033 & 8 \\

PIE-RGB-SAR~\cite{zhang2024asanet} & GF-3 / C-band SAR + RGB optical & 0.5 (optical); 3 (SAR) & $256\times256$ & 4,865 & 6 \\

Potsdam~\cite{rottensteiner2014isprs} & Aerial (RGB-NIR + DSM) & 0.05\,m & $6000 \times 6000$ & 38 & 6 \\

Sky-SA~\cite{zhu2025skysense} & Multi-source RS imagery & 0.05--153\,m & -- & 35,000 & 1,763 \\

SpaceNet-2~\cite{vanetten2019spacenet} & WorldView-3 / MS & 1.24\,m (0.3\,m PS) & $650 \times 650$ & 24,586 & 1 \\

SpaceNet-6~\cite{shermeyer2020spacenet} & WorldView-2 + Capella X-band SAR & 0.5\,m & $900 \times 900$& 3,401 & 1 \\

UAVid~\cite{LYU2020108} & DJI Phantom 3 Pro / Phantom 4 & -- & 4K & 300& 8 \\

UDD6~\cite{chen2018large} & DJI Phantom 4 UAV & -- & Variable  & 141 & 6 \\

Vaihingen~\cite{rottensteiner2012isprs} & Aerial (Orthophoto + DSM) & 0.09\,m & Variable & 33 & 6 \\

VDD~\cite{cai2025vdd}  & Mavic Air II UAV & -- & 4000 × 3000 & 400& 7 \\

WHU-OPT-SAR~\cite{LI2022102638} & GF-1 (RGB-NIR) + GF-3 SAR & 5\,m & $5556 \times 3704$ & 100 & 7 \\

YESeg-OPT-SAR~\cite{wei2024mgfnet} & Google Earth optical + SAR & 0.5\,m & $256 \times 256$ & 2,231 & 8 \\

\bottomrule
\end{tabular}%
}
\end{table*}

\subsection{Data Pre-processing} \label{sec:data_preprocessing}

As shown in Table~\ref{tab:dataset_summary}, the source datasets used to construct GeoScaleSeg-1M differ substantially in spatial resolution, sensor characteristics, annotation format, semantic taxonomy, and data storage format. Images acquired by different sensors vary in the number and configuration of spectral bands, while segmentation masks are stored as single-channel class-index maps, palette-indexed images, or RGB color-coded maps. These differences complicate direct integration of the source datasets. We therefore apply a unified preprocessing pipeline to harmonize data representations before constructing the multimodal image--text dataset. The pipeline comprises channel standardization, value normalization, image cropping, and semantic taxonomy alignment.

\noindent\textbf{Spectral Channel Standardization.} To satisfy the three-channel input requirement, we select the red, green, and blue bands from multispectral imagery. For example, we construct RGB images from the Sentinel-2 imagery in BigEarthNet v2.0~\cite{clasen2025reben} using B04 (red), B03 (green), and B02 (blue). For other multispectral datasets, we select the corresponding visible bands according to the band specifications of each sensor. This procedure converts multispectral imagery into a consistent three-channel RGB representation.

\noindent\textbf{Pixel-Value Normalization.} Remote sensing imagery from different sensors varies in data type and dynamic range (e.g., 16-bit integer data and floating-point reflectance values). To standardize pixel-value ranges and support stable model training, we apply a unified normalization procedure to all images. Specifically, we first clip pixel values to the interval between the $1\%$ and $99\%$ quantiles to reduce the influence of extreme outliers, then linearly rescale the clipped values to the 8-bit RGB range of $[0, 255]$.

\noindent\textbf{Image Cropping.} We crop co-registered remote sensing images and their corresponding segmentation masks using a sliding-window strategy, with a stride of 128 or 256 pixels depending on the source image dimensions. By default, we extract $512 \times 512$ patches to match the input resolution used for model training. In certain high-resolution UAV datasets, however, individual objects span large image regions, so $512 \times 512$ crops may truncate object structures and restrict the available spatial context. For these datasets, we extract $1024 \times 1024$ patches and resize them to $512 \times 512$, using bilinear interpolation for images and nearest-neighbor interpolation for segmentation masks. This approach preserves more complete object structures and broader scene context, including spatial relationships among objects, while maintaining a consistent model input resolution. When a sliding window extends beyond the source image boundaries, we zero-pad the out-of-bounds regions and use a geometric validity mask to identify pixels within the original image extent. Patches in which valid pixels occupy less than $80\%$ of the patch area are discarded. Throughout this process, identical cropping coordinates and padding operations are applied jointly to each image--mask pair to ensure spatial alignment and matching dimensions.

\noindent\textbf{Semantic Taxonomy Alignment.} We first merge semantically equivalent categories across the source datasets into a unified taxonomy of 50 semantic classes (Table~\ref{tab:GeoScaleSeg_categories}), establishing a consistent label space. We then convert annotations in heterogeneous formats into single-channel segmentation masks, assigning each pixel the integer ID of its corresponding class in the unified taxonomy.

\begin{table}[t]
\centering
\caption{Semantic categories contained in GeoScaleSeg-1M.}
\label{tab:GeoScaleSeg_categories}
\footnotesize
\setlength{\tabcolsep}{3pt}
\renewcommand{\arraystretch}{0.9}
\begin{tabularx}{\columnwidth}{@{}c X @{\hspace{0.8em}} c X@{}}
\toprule
\textbf{ID} & \textbf{Category} & \textbf{ID} & \textbf{Category} \\
\midrule
1  & Trees              & 26 & Ground Track Field \\
2  & Farmland           & 27 & Storage Tank \\
3  & Grassland          & 28 & Railway \\
4  & Water              & 29 & Apron \\
5  & Buildings          & 30 & Airport \\
6  & Barren Land        & 31 & Swimming Pool \\
7  & Roads              & 32 & Island \\
8  & Shrubland          & 33 & Factory \\
9  & Snow               & 34 & Baseball Diamond \\
10 & Wetland            & 35 & Roundabout \\
11 & Vineyard           & 36 & Runway \\
12 & Vehicle            & 37 & Wind Turbine \\
13 & Tennis Court       & 38 & Intersection \\
14 & Parking Lot        & 39 & Tundra \\
15 & Baseball Field     & 40 & Train Station \\
16 & Bridge             & 41 & Pipeline \\
17 & Soccer Ball Field  & 42 & Dam \\
18 & Orchard            & 43 & Reservoir \\
19 & Ship               & 44 & Athletic Track \\
20 & Harbor             & 45 & Train \\
21 & Plane              & 46 & Container \\
22 & Solar Panel        & 47 & Seat \\
23 & Greenhouse         & 48 & Hangar \\
24 & Basketball Court   & 49 & Badminton Court \\
25 & Highway            & 50 & Military Base \\
\bottomrule
\end{tabularx}
\end{table}

\subsection{Dataset Generation} \label{dataset_genearate}
\begin{figure*}
    \centering
    \includegraphics[width=1.0\linewidth]{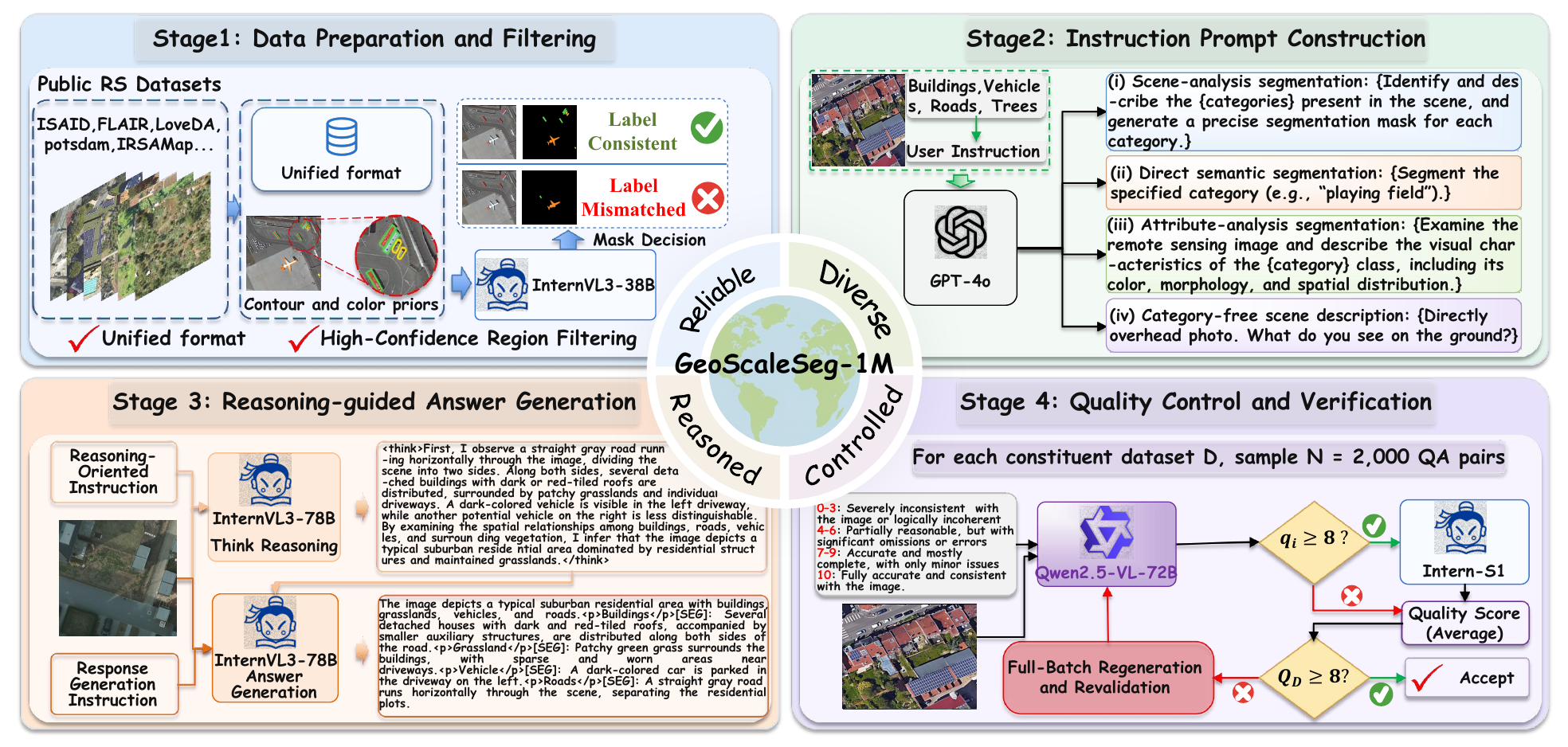}
    \caption{Overview of the GeoScaleSeg-1M dataset generation pipeline.}
    \label{fig:data_pipeline}
\end{figure*}

We develop an automated four-stage data generation pipeline, as illustrated in Fig.~\ref{fig:data_pipeline}. Each stage is described in detail below.

\begin{figure*}
    \centering
    \includegraphics[width=1.0\linewidth]{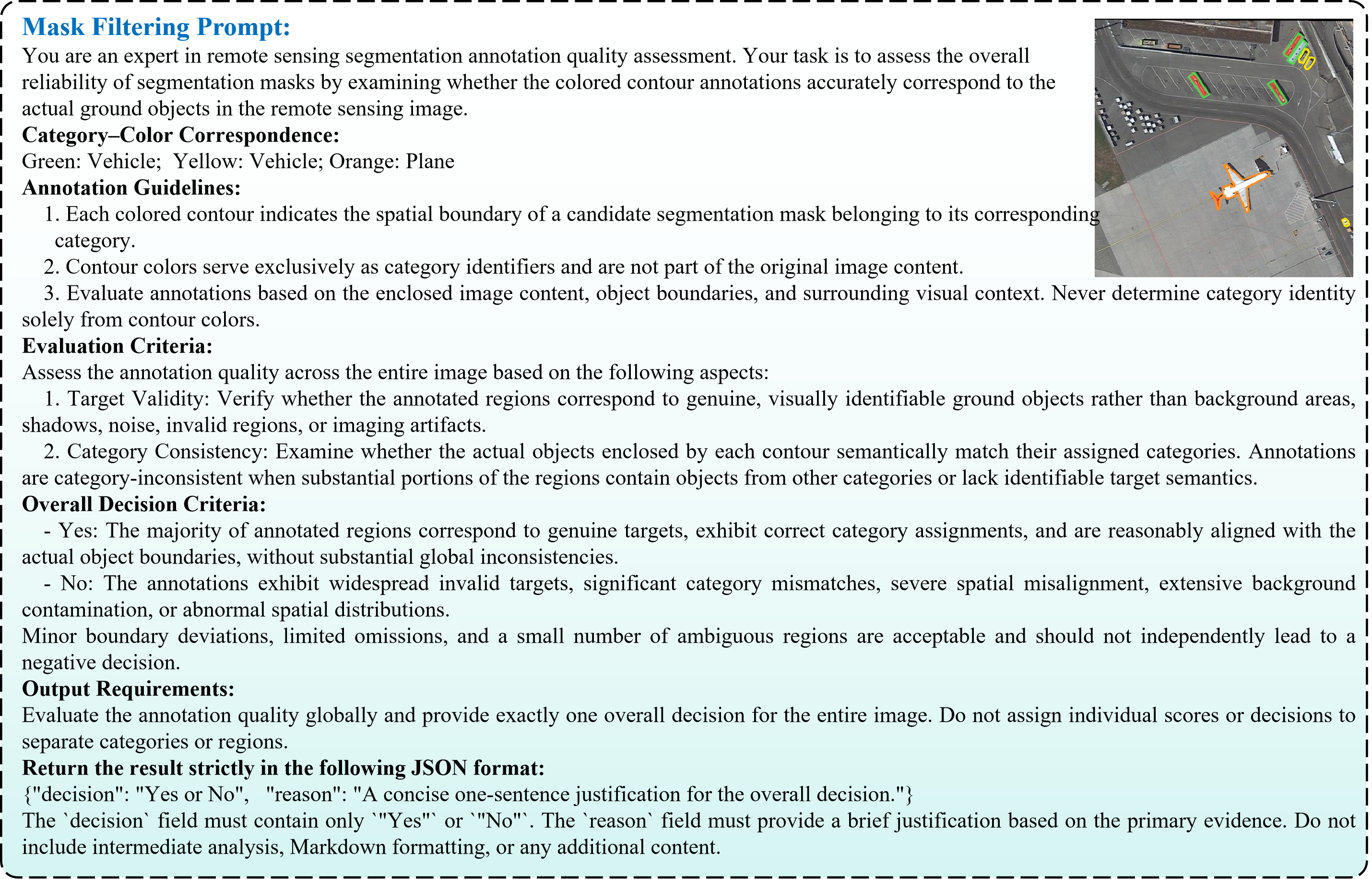}
    \caption{Prompt template for InternVL3-38B based mask filtering}
    \label{fig:mask_filtering}
\end{figure*}

\noindent \textbf{Stage 1: Data Preparation and Filtering.} We preprocess the source datasets and filter candidate mask annotations, as illustrated in Fig.~\ref{fig:data_pipeline} (Stage 1). Detailed preprocessing procedures are provided in Sec.~\ref{sec:data_preprocessing}. For mask filtering, we employ InternVL3-38B~\cite{zhu2025internvl3} as an automated evaluator to assess mask validity and semantic consistency with the corresponding remote sensing imagery. Specifically, we apply connected-component analysis to the ground-truth masks to identify connected regions within each semantic category and extract their external contours. We then overlay these contours on the original images using high-contrast colors to delineate target boundaries and distinguish annotated regions from the surrounding background, as shown in Fig.~\ref{fig:mask_filtering}. Given the contour-annotated images and the mapping between contour colors and semantic categories, we prompt InternVL3-38B to provide a binary validity judgment with an explanation for each candidate region. Regions judged invalid are discarded, while those judged valid are retained for subsequent instruction generation.

\begin{figure*}
    \centering
    \includegraphics[width=1.0\linewidth]{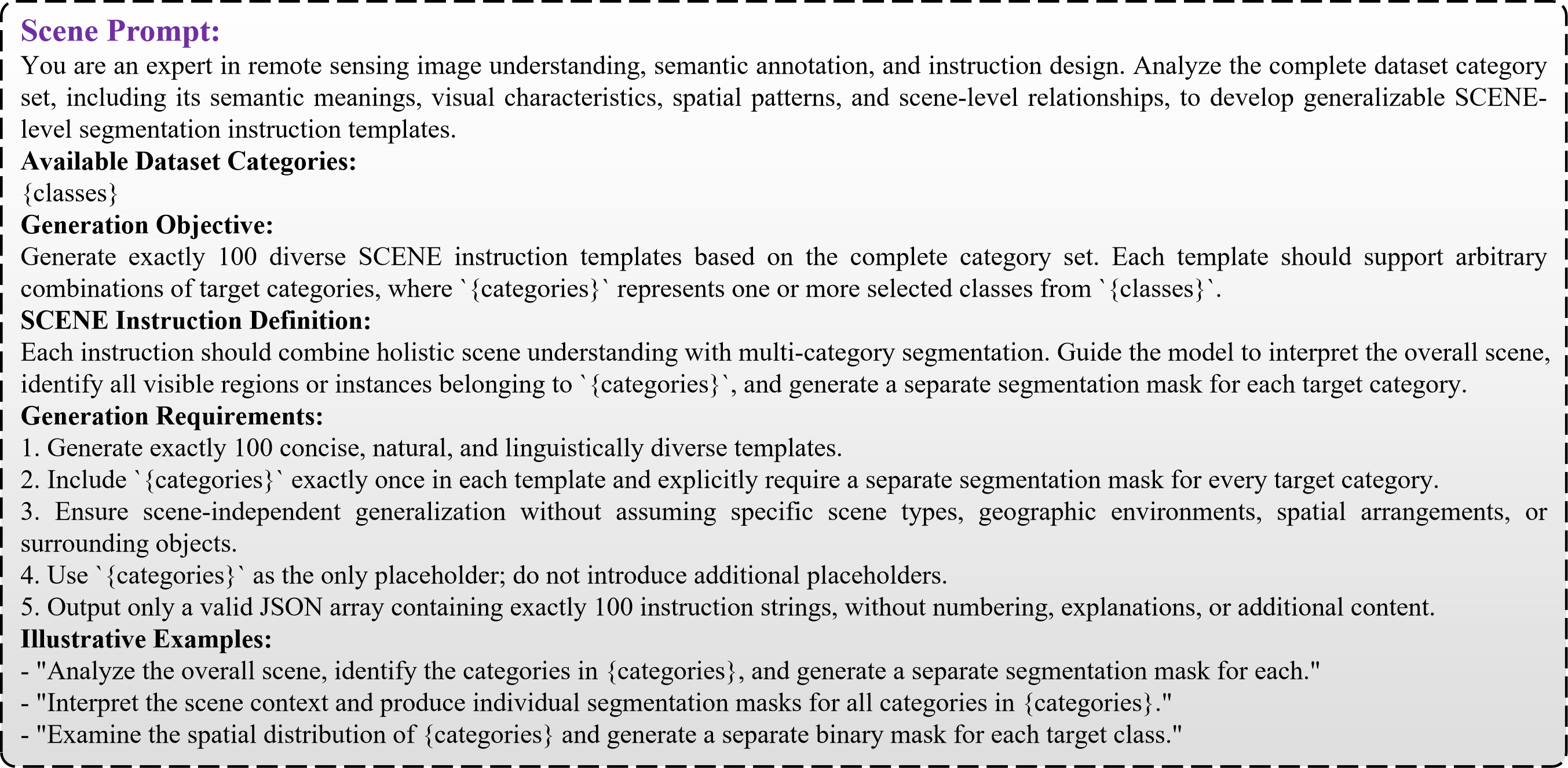}
    \caption{Prompt Template for generating Scene-Analysis Segmentation Instructions}
    \label{fig:scene_prompt}
\end{figure*}

\begin{figure*}
    \centering
    \includegraphics[width=1.0\linewidth]{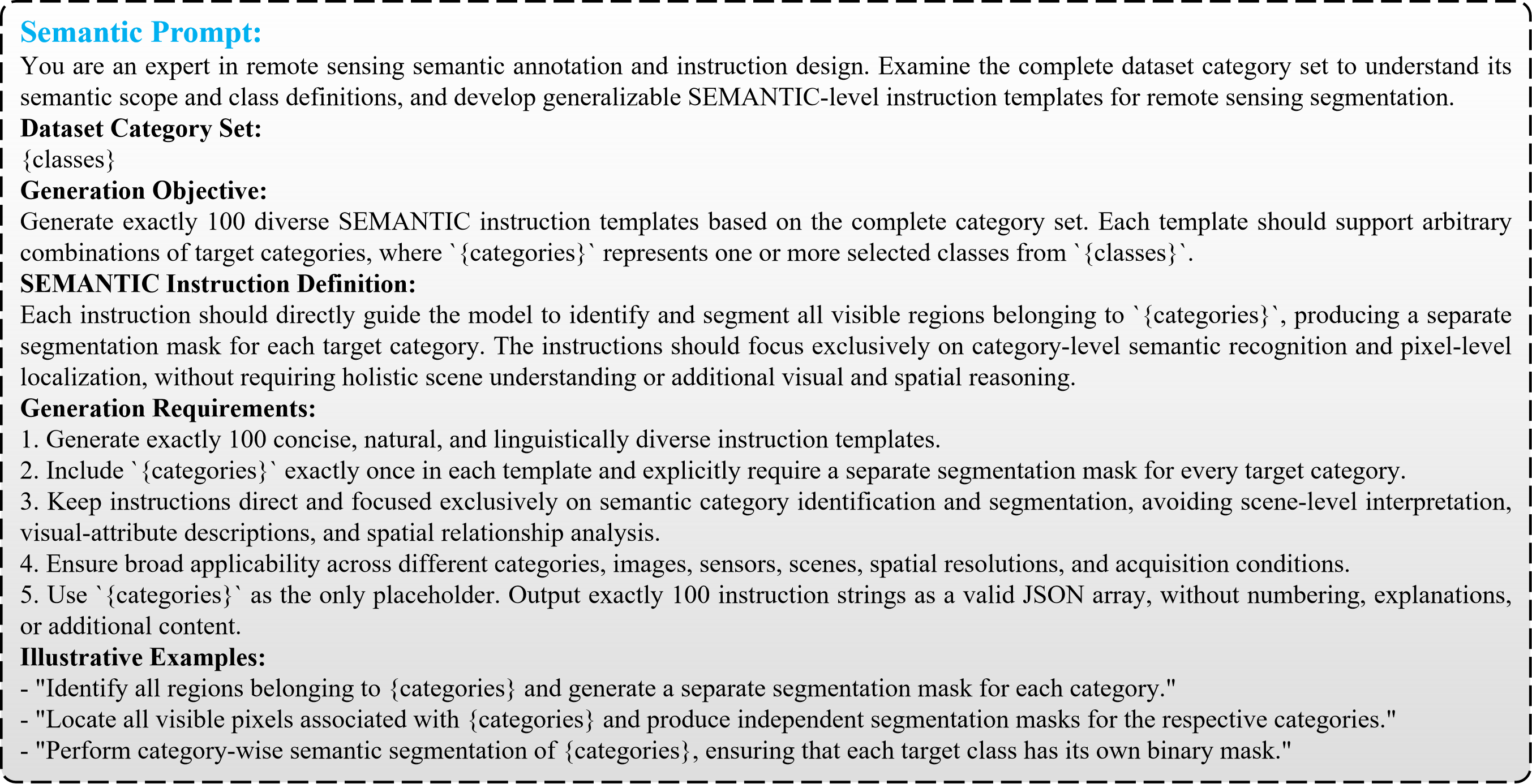}
    \caption{Prompt Template for generating Direct Semantic Segmentation Instructions}
    \label{fig:semantic_prompt}
\end{figure*}

\begin{figure*}
    \centering
    \includegraphics[width=1.0\linewidth]{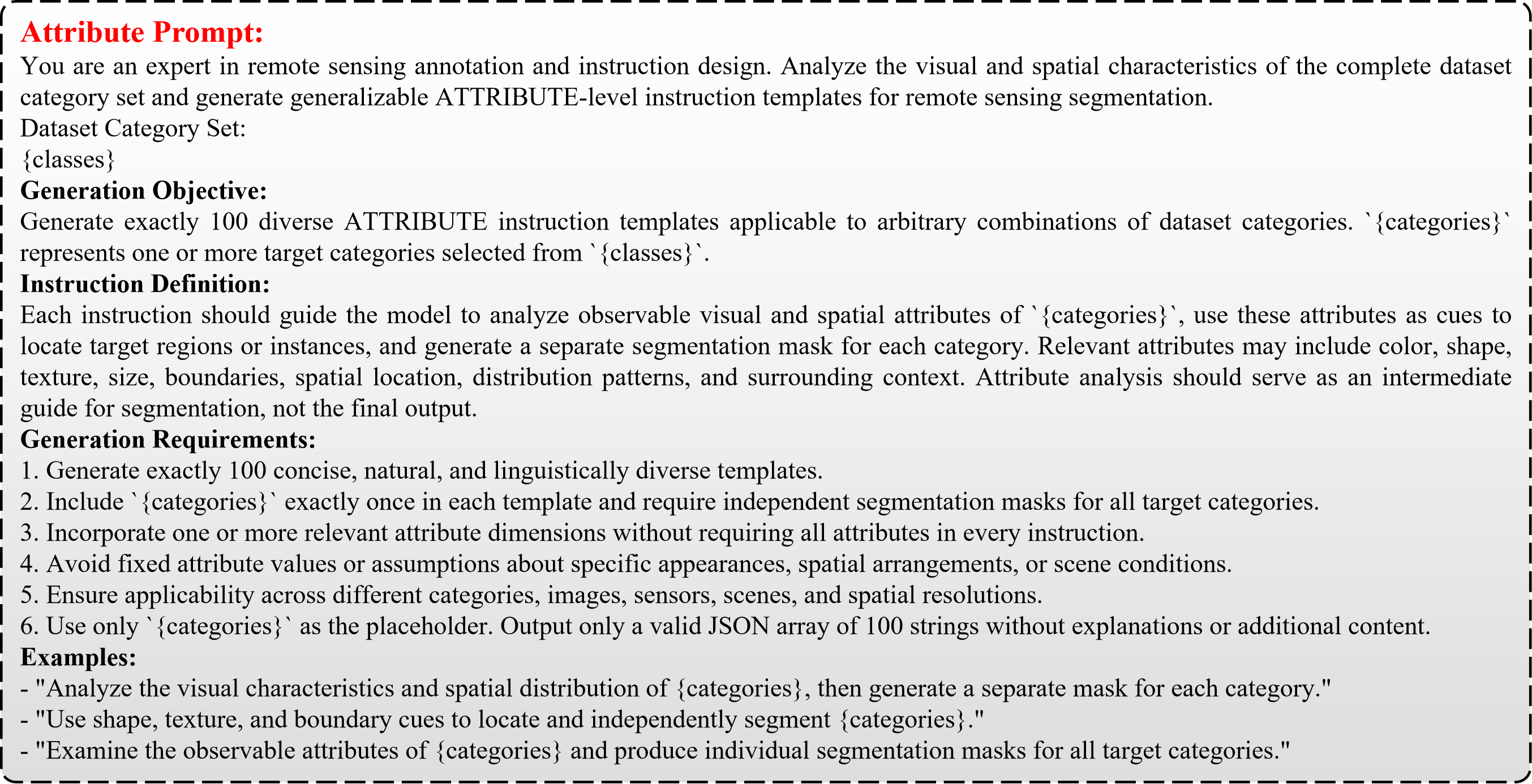}
    \caption{Prompt Template for generating Attribute-Analysis Segmentation Instructions}
    \label{fig:attribute_prompt}
\end{figure*}

\begin{figure*}
    \centering
    \includegraphics[width=1.0\linewidth]{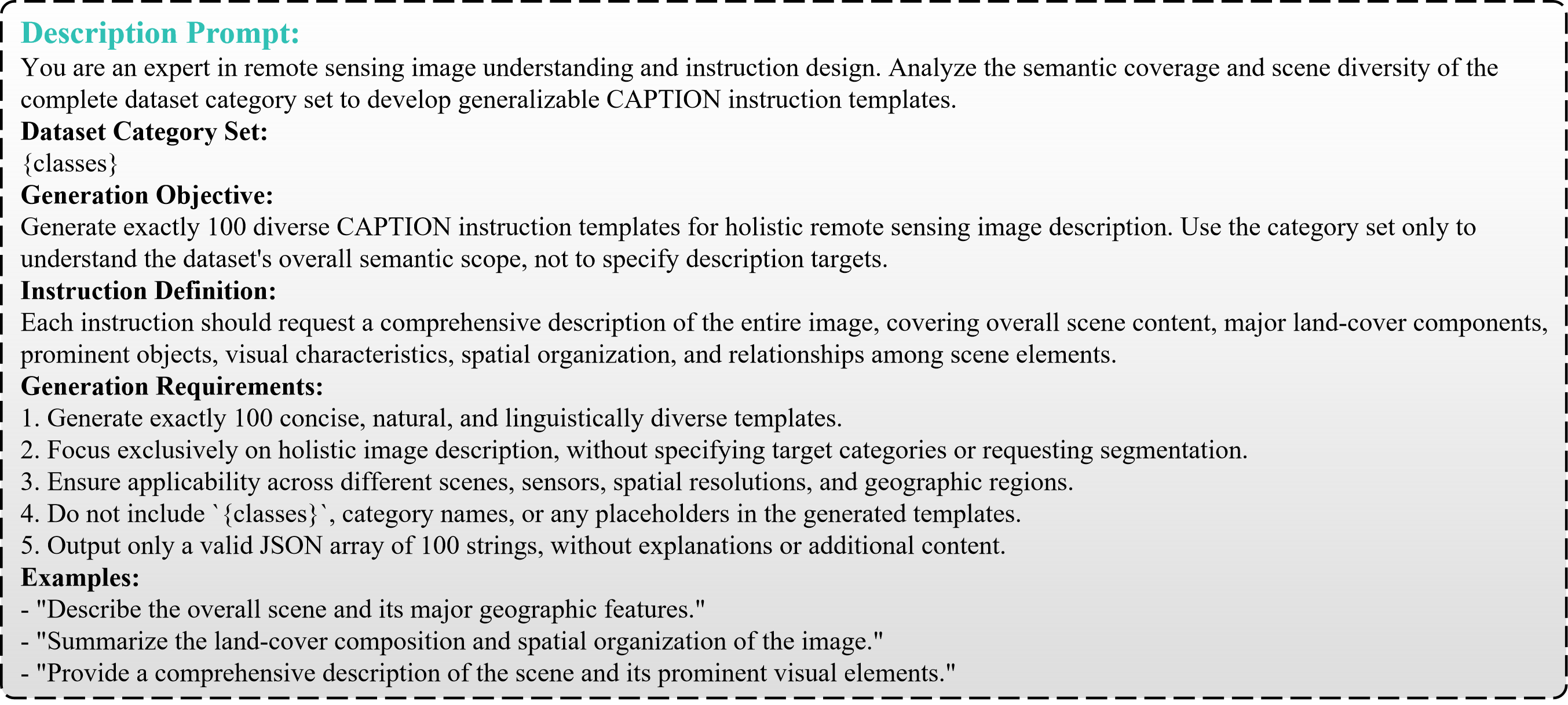}
    \caption{Prompt Template for generating Category-Free Scene Description Instructions}
    \label{fig:description_prompt}
\end{figure*}

\noindent \textbf{Stage 2: Instruction Prompt Construction.} As illustrated in Fig.~\ref{fig:data_pipeline} (Stage 2), we define four types of instruction prompts to enhance the multimodal understanding and reasoning capabilities of the model. We use GPT-4o~\cite{hurst2024gpt} to generate diverse, task-specific queries for each type, as detailed below:
\begin{itemize}
    \item \textbf{Scene Analysis Segmentation.} This instruction assesses hierarchical reasoning by requiring the model to progress from holistic scene understanding to target localization and segmentation. The corresponding instruction-generation template is shown in Fig.~\ref{fig:scene_prompt}.
    
    \item \textbf{Direct Semantic Segmentation.} This instruction assesses category recognition and fine-grained spatial localization by requiring the model to segment explicitly specified categories. The corresponding instruction-generation template is shown in Fig.~\ref{fig:semantic_prompt}.
    
    \item \textbf{Attribute Analysis Segmentation.} This instruction assesses the ability of the model to recognize fine-grained visual attributes of target categories and provide reasoned descriptions. The corresponding instruction-generation template is shown in Fig.~\ref{fig:attribute_prompt}.
    
    \item \textbf{Category-Free Scene Description.} This instruction assesses category-free scene understanding by prompting the model to generate holistic descriptions of remote sensing images. The corresponding instruction-generation template is shown in Fig.~\ref{fig:description_prompt}.
\end{itemize}

\begin{figure*}[h]
    \centering
    \includegraphics[width=1.0\linewidth]{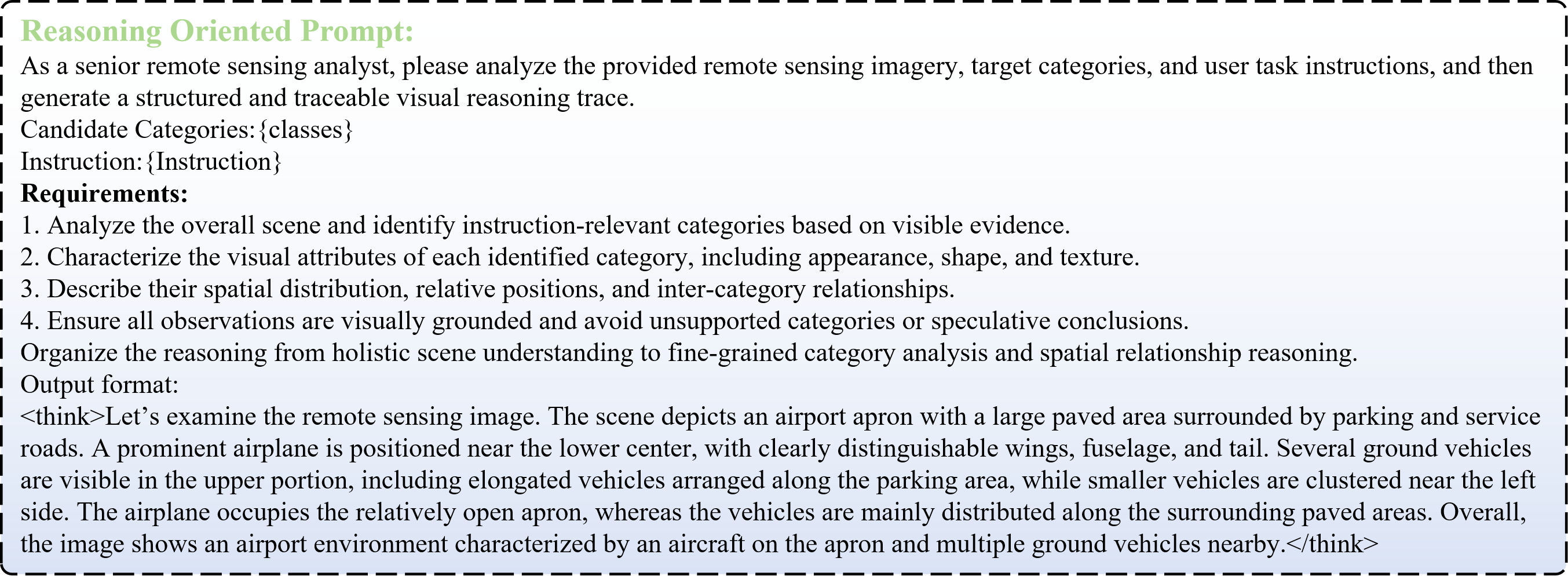}
    \caption{Prompt template for visual reasoning generation.}
    \label{fig:Reasoning_Oriented_Prompt}
\end{figure*}

\begin{figure*}[h]
    \centering
    \includegraphics[width=1.0\linewidth]{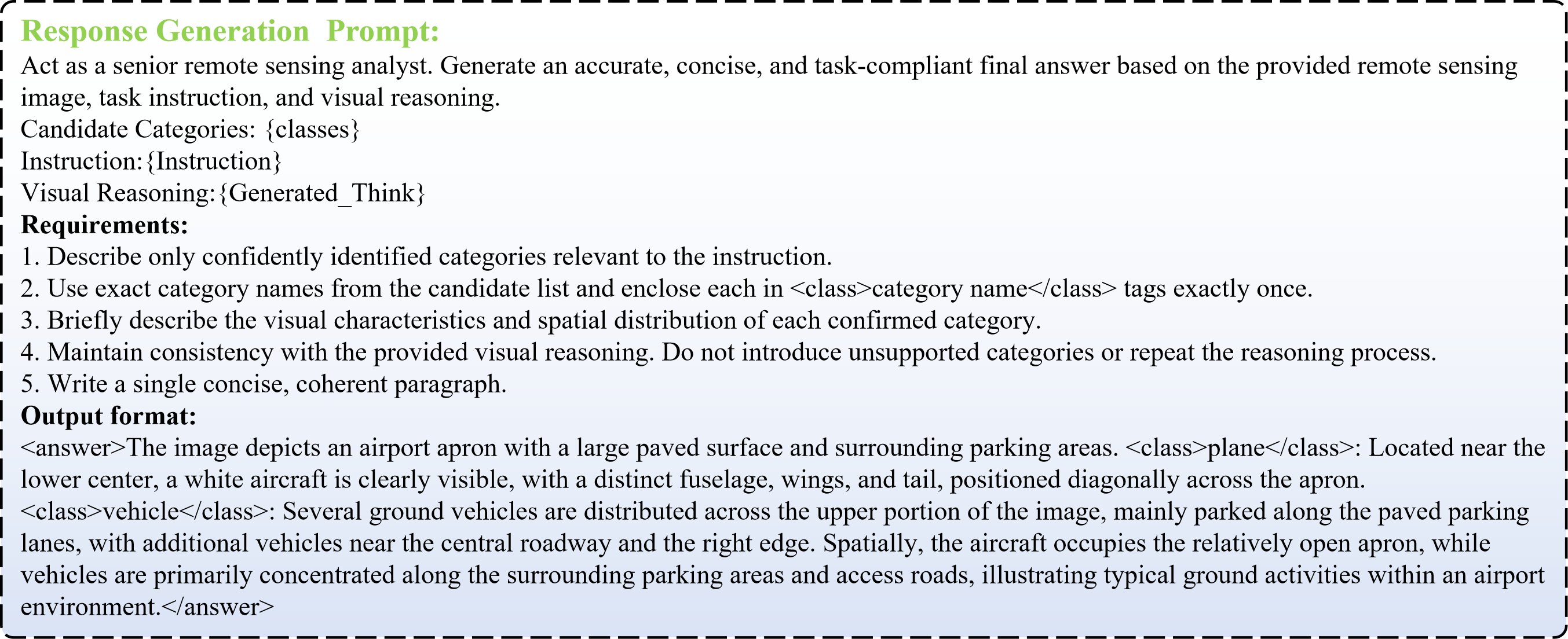}
    \caption{Prompt template for final answer generation.}
    \label{fig:Response_Generation_Prompt}
\end{figure*}

\noindent \textbf{Stage 3: Reasoning-Guided Answer Generation.} As illustrated in Fig.~\ref{fig:data_pipeline} (Stage 3), we use the open-source InternVL3-78B~\cite{zhu2025internvl3} model to generate responses in two steps based on remote sensing images, ground-truth masks, task instructions, and prompt templates. First, guided by the reasoning-oriented instruction in Fig.~\ref{fig:Reasoning_Oriented_Prompt}, the model generates a structured visual interpretation enclosed in \texttt{<think>...</think>} tags. This interpretation progresses from holistic scene understanding to fine-grained attribute characterization, spatial layout analysis, and reasoning about structural relationships involving targets relevant to the instruction. Second, the model uses this reasoning trace as an explicit visual prior and follows the response-generation instruction in Fig.~\ref{fig:Response_Generation_Prompt} to produce a final answer grounded in visual evidence. The final answer is enclosed in \texttt{<answer>...</answer>} tags, and its content is subsequently extracted.

We observe that the model does not consistently follow the \texttt{<p>category</p>[SEG]} syntax during direct generation. To address this issue, we adopt an intermediate format, \texttt{<class>category</class>}, and prompt the model to generate outputs accordingly. After generation, we perform automated verification of the generated outputs. Specifically, regular expressions are used to extract category names enclosed within the \texttt{<class></class>} tags. We then verify three conditions: whether the number of extracted categories matches the number specified in the prompt, whether the extracted category names exactly match the ground-truth labels of the corresponding sample, and whether the generated outputs satisfy the predefined formatting requirements. Finally, the validated outputs are converted into the target format, \texttt{<p>category</p>[SEG]}. Specifically, the \texttt{<p>...</p>} tags delimit the target text span, while \texttt{[SEG]} serves as the corresponding segmentation token, explicitly establishing the association between textual entities and mask supervision. Representative examples of the generated reasoning processes and segmentation responses are presented in Fig.~\ref{fig:data_pipeline}.

\begin{figure*}
    \centering
    \includegraphics[width=1.0\linewidth]{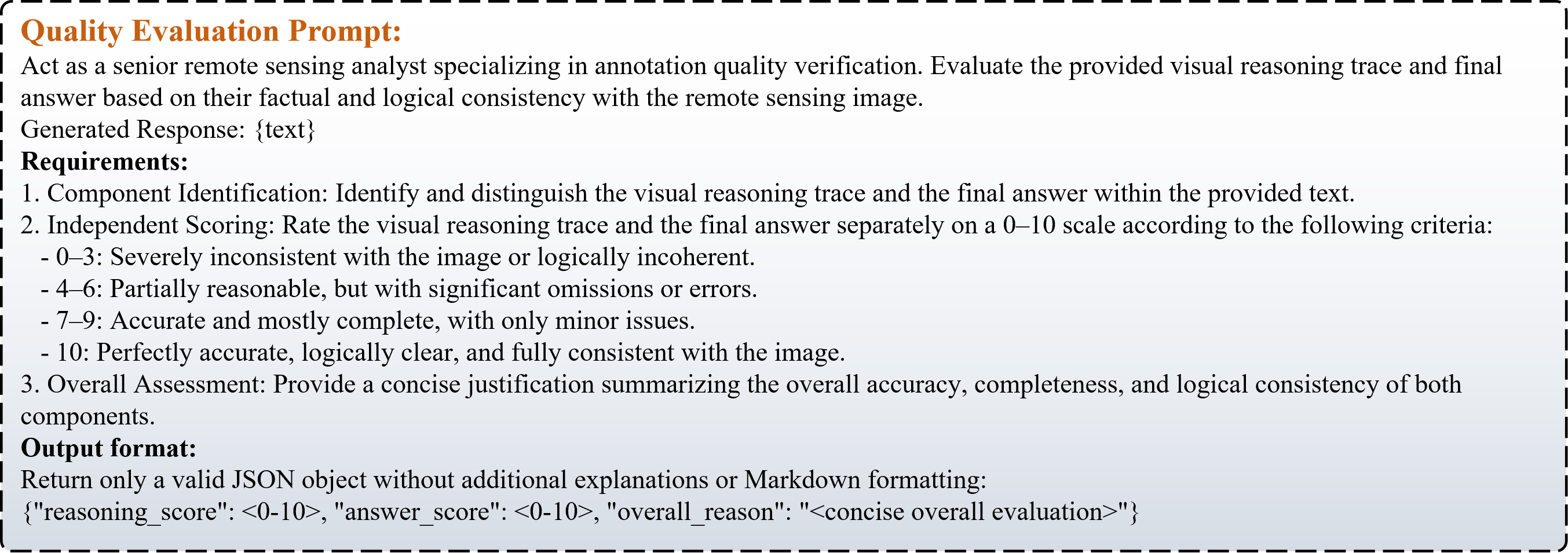}
    \caption{Prompt template for quality verification.}
    \label{fig:Quality_eval_prompt}
\end{figure*}

\noindent \textbf{Stage 4: Quality Control and Verification.} As illustrated in Fig.~\ref{fig:data_pipeline} (Stage 4), we conduct a two-stage quality audit of each constituent dataset $D$ to assess annotation reliability. Using a fixed random seed, we sample $N = 2{,}000$ image--text pairs from each dataset for evaluation. The evaluation prompt template is shown in Fig.~\ref{fig:Quality_eval_prompt}. In the first audit stage, Qwen2.5-VL-72B~\cite{bai2025qwen25vltechnicalreport} separately rates the visual reasoning trace and the final answer on a 0--10 scale, with 0--3 indicating severe inconsistency and 10 indicating complete visual and logical accuracy. For the $i$-th sampled pair, the initial score $q_i$ is the mean of these two ratings. Pairs with $q_i < 8$ retain $q_i$ as their audit score without proceeding to the second stage. Pairs with $q_i \ge 8$ undergo verification by Intern-S1~\cite{bai2025interns1scientificmultimodalfoundation} under the same scoring rubric, yielding a second-stage score $s_i$, defined as the mean of its ratings for the visual reasoning trace and the final answer. The sample-level audit score $r_i$ is therefore defined as:
\begin{equation}
r_i =
\begin{cases}
\frac{q_i}{2}, & \text{if } q_i < 8, \\
\frac{q_i + s_i}{2}, & \text{if } q_i \geq 8.
\end{cases}
\end{equation}
The overall quality score $Q_D \in [0, 10]$ for dataset $D$ is the mean audit score across all $N = 2{,}000$ sampled pairs:
\begin{equation}
Q_D = \frac{1}{N} \sum_{i=1}^{N} r_i.
\end{equation}
The sampled pairs are used solely to estimate batch-level annotation quality; their audit scores are not used to filter individual samples. If $Q_D \ge 8$, the annotation batch is accepted. Otherwise ($Q_D < 8$), the entire annotation batch associated with $D$ is regenerated and revalidated using the same two-stage protocol.

\subsection{More details about GeoScaleSeg-Bench}
GeoScaleSeg-Bench comprises 17,290 image--instruction--answer triplets paired with 40,406 ground-truth masks, corresponding to an average of approximately 2.34 masks per sample. To enable resolution-stratified evaluation across a wide range of spatial scales, we partition the benchmark into four GSD subsets: $[0.01, 0.1)\,\text{m}$, $[0.1, 1)\,\text{m}$, $[1, 10)\,\text{m}$, and $[10, +\infty)\,\text{m}$. The sample distribution across these subsets is illustrated in Fig.~2(a) of the main paper. The benchmark covers 46 semantic categories under a unified taxonomy. The complete taxonomy is provided in Table~\ref{tab:GeoScaleSeg_Bench_categories}.
\begin{table}[t]
\centering
\caption{Semantic categories contained in GeoScaleSeg-Bench.}
\label{tab:GeoScaleSeg_Bench_categories}
\footnotesize
\setlength{\tabcolsep}{3pt}
\renewcommand{\arraystretch}{0.9}
\begin{tabularx}{\columnwidth}{@{}c X @{\hspace{0.8em}} c X@{}}
\toprule
\textbf{ID} & \textbf{Category} & \textbf{ID} & \textbf{Category} \\
\midrule
1  & Trees              & 24 & Basketball Court \\
2  & Farmland           & 25 & Highway \\
3  & Grassland          & 26 & Ground Track Field \\
4  & Water              & 27 & Storage Tank \\
5  & Buildings          & 28 & Railway \\
6  & Barren Land        & 29 & Apron \\
7  & Roads              & 30 & Airport \\
8  & Shrubland          & 31 & Swimming Pool \\
9  & Snow               & 32 & Island \\
10 & Wetland            & 33 & Factory \\
11 & Vineyard           & 34 & Baseball Diamond \\
12 & Vehicle            & 35 & Roundabout \\
13 & Tennis Court       & 36 & Runway \\
14 & Parking Lot        & 37 & Wind Turbine \\
15 & Baseball Field     & 38 & Intersection \\
16 & Bridge             & 40 & Train Station \\
17 & Soccer Ball Field  & 41 & Pipeline \\
18 & Orchard            & 42 & Dam \\
19 & Ship               & 43 & Reservoir \\
20 & Harbor             & 44 & Athletic Track \\
21 & Plane              & 45 & Train \\
22 & Solar Panel        & 46 & Container \\
23 & Greenhouse         & 47 & Seat \\
\bottomrule
\end{tabularx}
\end{table}
\subsection{Detailed Dataset Statistics}
Table~\ref{tab:dataset_statistics} provides a detailed summary of the data splits and sample utilization of the source datasets used to construct GeoScaleSeg-Bench, together with their corresponding training subsets in GeoScaleSeg-1M. All reported counts represent the actual numbers of valid image samples retained after applying the standardized preprocessing pipeline described in Section~\ref{sec:data_preprocessing}.

To construct GeoScaleSeg-Bench from the validation splits of the source datasets, we adopt a two-stage curation strategy. First, we perform balanced sampling across source datasets to mitigate evaluation bias toward larger datasets. We then rank candidate images according to the number of semantic categories they contain, prioritizing scenes with richer semantic content and greater diversity.

Specifically, for source datasets marked with $^*$, the reported counts are obtained by applying the preprocessing pipeline described in Section~\ref{sec:data_preprocessing} to their official training and validation splits. In contrast, for OpenEarthMap-SAR (marked with $^{**}$), ground-truth annotations are publicly available only for the training set. We therefore manually partition the labeled data into strictly disjoint training and testing subsets.
\begin{table*}[t]
    \centering
    \caption{Statistics of the data splits illustrating the correspondence between the GeoScaleSeg-Bench evaluation benchmark and its associated subset of the GeoScaleSeg-1M training set across shared source datasets. $^*$ denotes source datasets processed via the aforementioned preprocessing pipeline, while $^{**}$ indicates datasets without official splits that are manually partitioned.}
    \small
    \setlength{\tabcolsep}{8pt}
    \renewcommand{\arraystretch}{1.15}
    \begin{tabular}{lcccc}
        \toprule
        \multirow{2}{*}{Dataset} &\multicolumn{2}{c}{Train} & \multicolumn{2}{c}{Validation} \\
        \cmidrule(lr){2-3} \cmidrule(lr){4-5}
        & Source & GeoScaleSeg-1M & Source & GeoScaleSeg-Bench  \\
        \midrule
        2021LoveDA &2,522 &2,484 &1,669 & 1,167 \\
        AerialImageLabeling\textsuperscript{*} &25,503 &18,879 &4,720 &1,355 \\
        BigEarthNet &106,256 &83,508 &11,805 &1,355 \\
        Chesapeake\textsuperscript{*} &133,603 & 132,788&26,180 &1,354 \\
        FLAIR &61,712 &60,846 &15,700 &1,355 \\
        Globe230K &198,783 &198,783 &22,237 &1,354 \\
        OpenEarthMap\textsuperscript{*} &25,884  &24,598 &4,314 &1,355 \\
        OpenEarthMap-SAR\textsuperscript{**} &37,982 &32,986 &4,996 & 1,355 \\
        Potsdam\textsuperscript{*} &6,912 &6,332 &2,816 &1,355 \\
        SpaceNet-v2\textsuperscript{*} &9,285 &7,644 &2,114 &1,355 \\
        SpaceNet-v6\textsuperscript{*} &10,883 &10,320 &2,720 &1,355 \\
        Vaihingen\textsuperscript{*} &2,128 &1,891 &581 &521 \\
        IRSAMap &4957 &3,888 &912 &887 \\
        LandCover.ai &9,072 & 7,836&1,602 &1,167 \\
        \bottomrule
    \end{tabular}
    \label{tab:dataset_statistics}
\end{table*}

\section{Additional Experimental Details}\label{sec:exp_details}

\subsection{Comparison with Other Architectures}
Table~\ref{tab:architecture_comparison} compares GeoScaleSeg with representative general-purpose and remote sensing instruction-driven segmentation models in terms of the vision encoder, encoder configuration, LLM backbone, and mask decoder. 

For mask decoding, LISA and EarthMind use decoders from the SAM/SAM2 family, whereas PSALM, UniGeoSeg, SegEarth-R2, and GeoScaleSeg use Mask2Former for dense mask prediction. 

For visual encoding, LISA, EarthMind, and SegEarth-R2 employ \textbf{dual-encoder} architectures that extract and combine features from two separate vision branches to support semantic understanding and spatial localization. In contrast, GeoScaleSeg adopts a \textbf{single-encoder} design built on a hierarchical Swin-L backbone, directly supplying multi-scale features to Mask2Former. By comparison, PixelLM and GeoPix rely on non-hierarchical CLIP-L encoders, whereas PSALM and UniGeoSeg utilize the lower-capacity hierarchical Swin-B.  

For language modeling, GeoScaleSeg uses Qwen3-1.7B for instruction-driven reasoning. This LLM has fewer parameters than the 7B backbones used by LISA, PixelLM, and GeoPix and the 3B backbones used by EarthMind and SegEarth-R2.

\begin{table*}[t]
\centering
\caption{Architectural comparison of representative general-purpose and remote sensing instruction-driven segmentation methods.}
\label{tab:architecture_comparison}
\footnotesize
\setlength{\tabcolsep}{4pt}
\renewcommand{\arraystretch}{1.3}

\begin{tabular*}{\textwidth}{
@{\extracolsep{\fill}}
>{\raggedright\arraybackslash}p{1.65cm}
>{\raggedright\arraybackslash}p{4.1cm}
>{\raggedright\arraybackslash}p{2.65cm}
>{\raggedright\arraybackslash}p{2.8cm}
>{\raggedright\arraybackslash}p{3.0cm}
@{}
}
\toprule
\textbf{Method} &
\textbf{Vision Encoder} &
\textbf{Encoder Config} &
\textbf{LLM} &
\textbf{Mask Decoder} \\
\midrule
\addlinespace[3pt]

LISA & CLIP-L + SAM ViT-H & Dual & Vicuna-7B & SAM \\

PixelLM & CLIP-L & Single & Vicuna-7B & Pixel decoder \\

PSALM & Swin-B & Single & Phi-1.5 (1.3B) & Mask2Former \\

EarthMind & InternViT + SAM2 Hiera & Dual & Qwen2.5-3B & SAM2 \\

SegEarth-R2 & Swin-B + SigLIP-SO400M-Patch14-384 & Dual & Mipha-3B & Mask2Former \\

UniGeoSeg & Swin-B & Single & Phi-1.5 (1.3B) & Mask2Former \\ 

GeoPix & CLIP-L & Single & Llama-2-7B & Mask Predictor (CLM) \\
\midrule
GeoScaleSeg & Swin-L & Single & Qwen3-1.7B & Mask2Former \\
\bottomrule
\end{tabular*}

\vspace{3pt}
\begin{minipage}{\textwidth}
\footnotesize
\textit{Note:} Single and Dual denote single-encoder and dual-encoder configurations, respectively.
\end{minipage}
\end{table*}

\subsection{Multi-Stage Training Strategy}
To stabilize optimization and facilitate cross-scale visual-language alignment, we adopt a three-stage progressive training strategy for GeoScaleSeg:
\begin{itemize}
    \item \textbf{Stage 1: Visual Feature Alignment.} We first pre-train the visual branch on a large-scale collection of EarthDial~\cite{soni2025earthdial} subsets spanning diverse GSD regimes, including SatlasPretrain (Landsat 8, Sentinel-2, and NAIP), NWPU-RESISC45, RSICD, RSITMD, SkyScript, Sydney, UCM, EuroSAT, PatternNet, and TreeSatAI. All training samples are converted into a unified format using the preprocessing pipeline described in Sec.~\ref{sec:data_preprocessing}. This stage uses image captioning, scene classification, and visual question answering to learn unified visual representations from heterogeneous remote sensing imagery. We freeze the LLM and Mask2Former and optimize only the Swin backbone and visual projection layer to adapt the visual branch to diverse GSDs and data from different sensors.
    
    \item \textbf{Stage 2: Instruction-Following Fine-Tuning.} We then perform instruction fine-tuning on the full GeoScaleSeg-1M dataset. We adapt the LLM using LoRA and unfreeze the LM head to learn the newly introduced special tokens: \texttt{<p>}, \texttt{</p>}, and \texttt{[SEG]}. The Swin backbone, visual projection layer, and Mask2Former remain frozen. This stage aims to improve remote sensing understanding and instruction following while retaining general knowledge acquired during pre-training.
    
    \item \textbf{Stage 3: Joint Segmentation Optimization.} In the final stage, we adopt joint optimization to align vision--language reasoning with pixel-level segmentation. Specifically, we keep the visual projection layer and LM head frozen and jointly optimize the Swin backbone, Mask2Former, and the LoRA parameters of the LLM. The LoRA rank is set to half the value used in Stage 2. The overall training objective comprises four components: the autoregressive text generation loss, the mask prediction loss, and the proposed HRSC and SCAD losses.
\end{itemize}
Detailed training configurations are provided in Table~\ref{tab:train_hyperparams_supp}.

\begin{table*}[t]
\centering
\caption{Training configurations for the three-stage training procedure.}
\label{tab:train_hyperparams_supp}
\small
\setlength{\tabcolsep}{5pt}
\renewcommand{\arraystretch}{1.25}

\begin{tabularx}{\textwidth}{
@{}
>{\raggedright\arraybackslash}X c c c
@{\hspace{8pt}}
>{\raggedright\arraybackslash}X c
>{\raggedright\arraybackslash}X c
@{}
}
\toprule
\multicolumn{4}{c}{\textbf{Stage-wise Training Configuration}}
&
\multicolumn{4}{c}{\textbf{Shared Training Configuration}} \\
\cmidrule(lr){1-4}
\cmidrule(lr){5-8}

\textbf{Stage} &
\textbf{Epochs} &
\textbf{LR} &
\textbf{LoRA $r$} &
\textbf{Hyperparameter} & \textbf{Value} &
\textbf{Hyperparameter} & \textbf{Value} \\
\midrule

\multirow{2}{*}{\shortstack[l]{\textbf{Stage 1}\\Visual Align.}}
& \multirow{2}{*}{1}
& \multirow{2}{*}{$1\times10^{-4}$}
& \multirow{2}{*}{--}
& Precision & bfloat16
& Hardware & NVIDIA A100 \\

& & & &
Input Res. & $512\times512$
& Max. Seq. Len. & 8,192 \\

\midrule

\multirow{2}{*}{\shortstack[l]{\textbf{Stage 2}\\Instruction SFT}}
& \multirow{2}{*}{1}
& \multirow{2}{*}{$1\times10^{-4}$}
& \multirow{2}{*}{32}
& Batch/GPU & 12
& Global Batch & 96 \\

& & & &
Optimizer & AdamW
& ZeRO & ZeRO-2 \\

\midrule

\multirow{2}{*}{\shortstack[l]{\textbf{Stage 3}\\Joint Seg. Opt.}}
& \multirow{2}{*}{3}
& \multirow{2}{*}{$1\times10^{-4}$}
& \multirow{2}{*}{16}
& LR Scheduler & Cosine Decay
& Warmup Ratio & 0.01 \\

& & & &
Weight Decay & 0.0
& Workers/GPU & 1 \\

\bottomrule
\end{tabularx}

\vspace{3pt}
\begin{minipage}{\textwidth}
\footnotesize
\textit{Abbreviations:}
Align., alignment; SFT, supervised fine-tuning;
Seg., segmentation; Opt., optimization;
LR, learning rate; LoRA, low-rank adaptation;
Res., resolution; Seq., sequence;
Workers/GPU, data-loader workers per GPU.
\end{minipage}

\end{table*}

\subsection{Additional Ablation Experiments}
\noindent \textbf{Impact of Multi-Scale Visual Distillation.}
We evaluate HRSC supervision at encoder feature stages $\{E_1, E_2, E_3, E_4\}$ (see Fig.~3 of the main paper) by comparing single-scale and joint multi-scale configurations on four representative datasets (Table~\ref{tab:Spatia_Scale}). Under single-scale supervision, intermediate stages, particularly $E_3$, generally outperform the deepest stage $E_4$, suggesting a more favorable balance between spatial detail and semantic abstraction. Joint supervision of all four stages achieves the highest oIoU among the evaluated configurations on all four datasets, with scores of 79.9\%, 71.9\%, 71.1\%, and 76.0\%. These results support the effectiveness of joint HRSC supervision at multiple encoder stages for improving segmentation under GSD-induced degradation.

\begin{table}[h]
\centering
\small
\caption{Ablation study of HRSC supervision across different visual encoder stages (oIoU, \%).}
\label{tab:Spatia_Scale}
\renewcommand{\arraystretch}{1.15}

\begin{tabular*}{\linewidth}{@{\extracolsep{\fill}}cccccccc}
\toprule
\textbf{E1} & \textbf{E2} & \textbf{E3} & \textbf{E4} 
& \textbf{VAIH} & \textbf{GLOBE} & \textbf{IRSA} & \textbf{OEMS} \\
\midrule
\cmark & \xmark & \xmark & \xmark & 79.5 & 71.7 & 70.5 & 75.7 \\
\xmark & \cmark & \xmark & \xmark & 79.3 & 71.7 & 70.4 & 75.8 \\
\xmark & \xmark & \cmark & \xmark & 79.5 & 71.8 & 70.9 & 75.7 \\
\xmark & \xmark & \xmark & \cmark & 79.3 & 71.3 & 70.7 & 75.4 \\
\cmark & \cmark & \cmark & \cmark & \textbf{79.9} & \textbf{71.9} & \textbf{71.1} & \textbf{76.0} \\
\bottomrule
\end{tabular*}
\vspace{-12pt}
\begin{minipage}{\linewidth}
\footnotesize
\textit{note:} VAIH: Vaihingen; GLOBE: Globe230K; IRSA: IRSAMap; OEMS: OpenEarthMapSAR-RGB.
\end{minipage}
\end{table}

\noindent\textbf{Scale Selection for Affinity Modeling.} To assess scale selection for SCAD, we compare supervision at individual pixel decoder scales $\{D_1, D_2, D_3, D_4\}$ (see Fig.~3 of the main paper) with joint supervision across all four scales (Table~\ref{tab:affinity_scales}). Supervision at $D_2$ alone outperforms the other single-scale configurations and joint four-scale supervision on all four datasets, achieving oIoU scores of 79.9\%, 71.9\%, 71.1\%, and 76.0\%. For instruction-guided local affinity modeling, the intermediate resolution of $D_2$ may help preserve boundary detail while limiting the over-smoothing associated with coarser scales ($D_3, D_4$) and the high-frequency noise associated with $D_1$. We therefore adopt $D_2$ as the default scale for SCAD.

\begin{table}[h]
\centering
\small
\caption{Ablation study of SCAD across different pixel decoder scales (oIoU, \%).}
\label{tab:affinity_scales}
\renewcommand{\arraystretch}{1.15}
\begin{tabular*}{\linewidth}{@{\extracolsep{\fill}}cccccccc}
\toprule
\textbf{D1} & \textbf{D2} & \textbf{D3} & \textbf{D4} &
\textbf{VAIH} & \textbf{GLOBE} & \textbf{IRSA} & \textbf{OEMS} \\
\midrule
\cmark & \xmark & \xmark & \xmark & 79.1 & 71.8 & 70.9 & 75.7 \\
\xmark & \cmark & \xmark & \xmark & \textbf{79.9} & \textbf{71.9} & \textbf{71.1} & \textbf{76.0} \\
\xmark & \xmark & \cmark & \xmark & 79.4 & 71.6 & 70.8 & 75.8 \\
\xmark & \xmark & \xmark & \cmark & 79.4 & 71.7 & 70.6 & 75.7 \\
\cmark & \cmark & \cmark & \cmark & 79.4 & 71.7 & 70.7 & 75.6 \\
\bottomrule
\end{tabular*}
\vspace{-12pt}
\begin{minipage}{\linewidth}
\footnotesize
\textit{note:} VAIH: Vaihingen; GLOBE: Globe230K; IRSA: IRSAMap; OEMS: OpenEarthMapSAR-RGB.
\end{minipage}
\end{table}

\section{Additional Qualitative Results of GeoScaleSeg} \label{sec:additional_qualitative_results}

\subsection{Qualitative Heatmap Visualizations of SCAD} \label{sec:scad_vis}
\begin{figure*}
    \centering
    \includegraphics[width=1.0\linewidth]{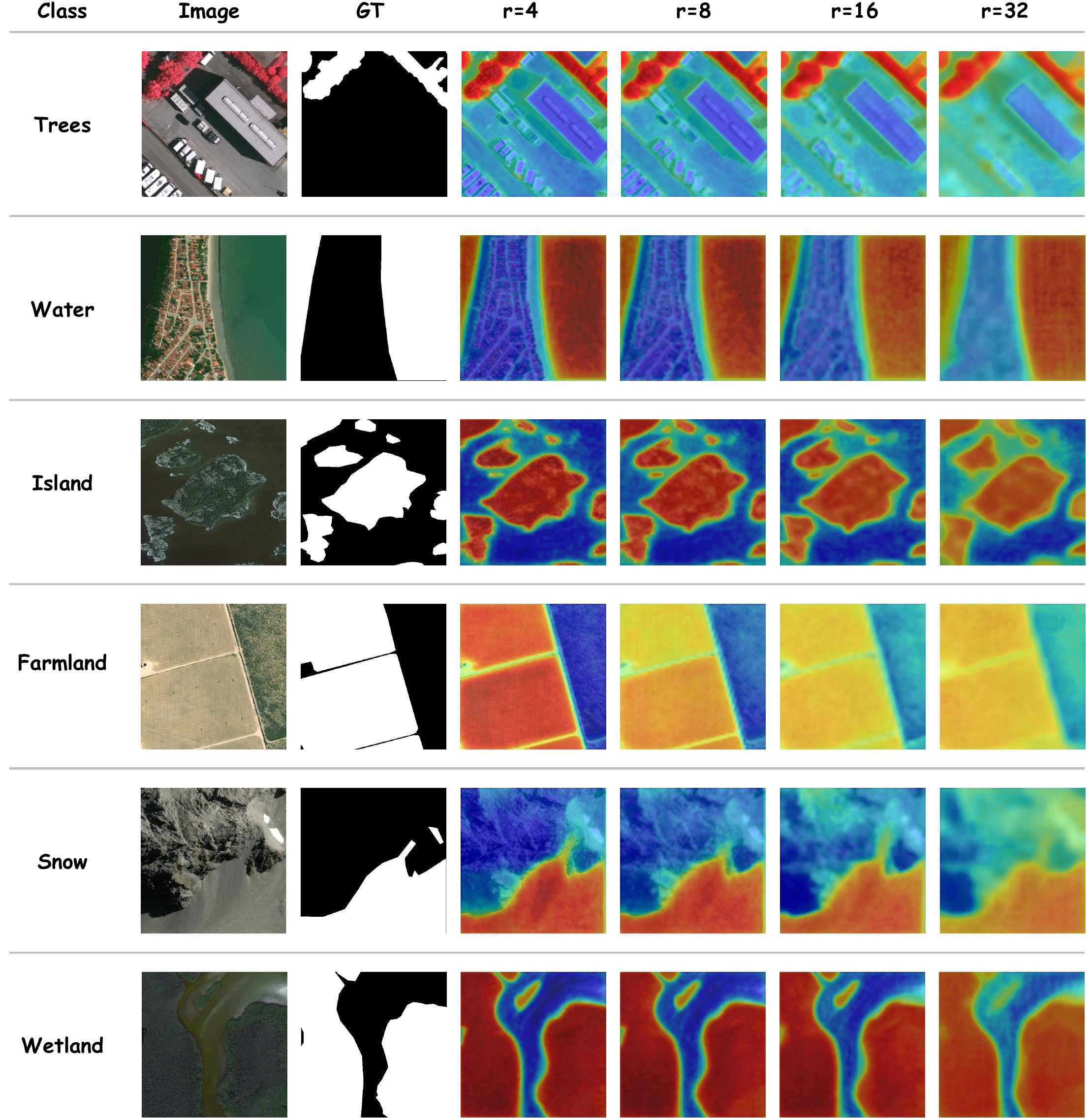}
    \caption{Qualitative affinity heatmap visualizations of SCAD across diverse remote sensing scenes.}
    \label{fig:scad_vis_1}
\end{figure*}

\begin{figure*}
    \centering
    \includegraphics[width=0.98\linewidth]{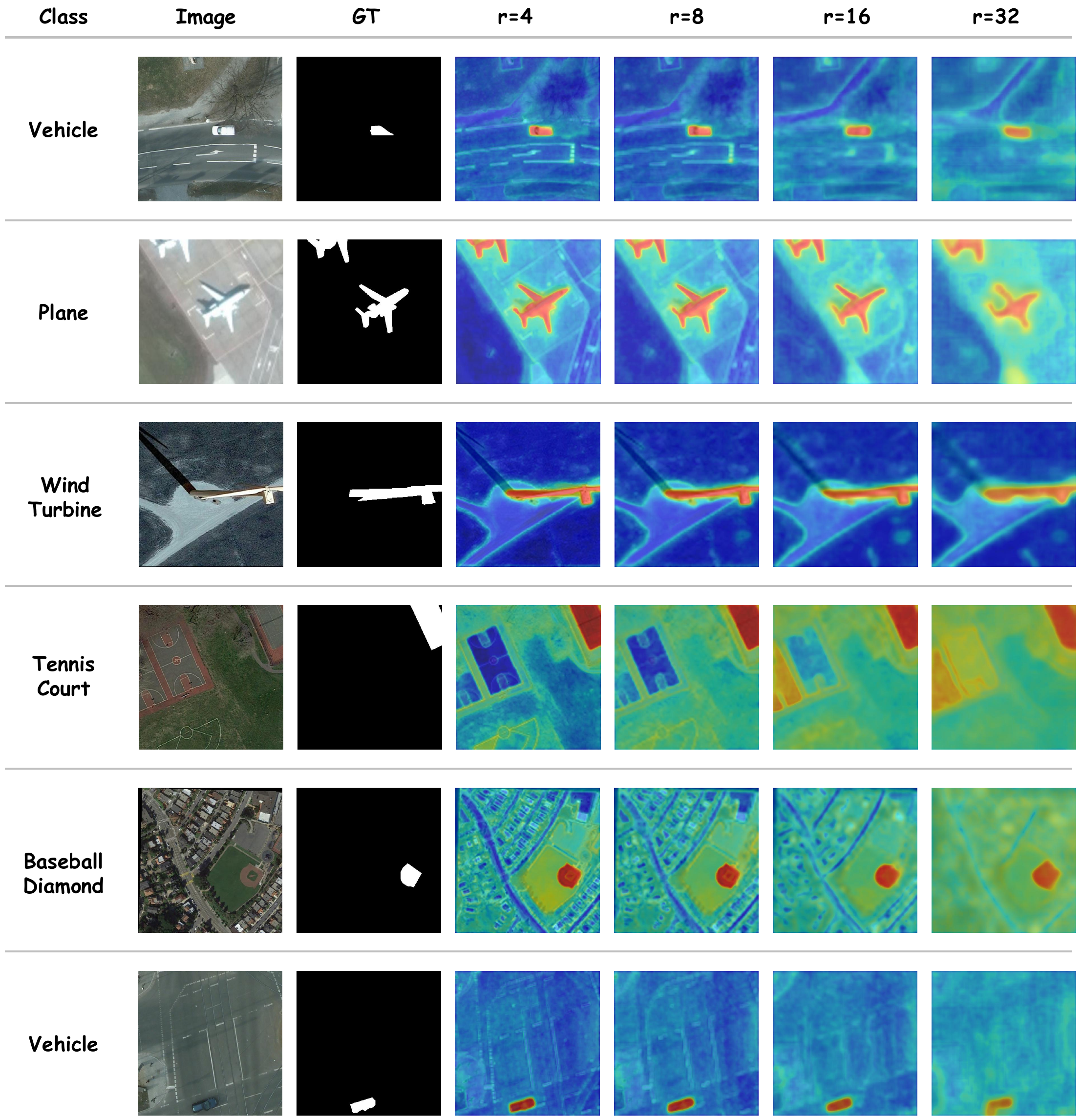}
    \caption{Qualitative affinity heatmap visualizations of SCAD across diverse remote sensing scenes.}
    \label{fig:scad_vis_2}
\end{figure*}

Figs.~\ref{fig:scad_vis_1} and~\ref{fig:scad_vis_2} present additional qualitative visualizations of affinity heatmaps obtained with SCAD across a wider range of remote sensing categories at four downsampling ratios ($r \in \{4, 8, 16, 32\}$). The examples include spatially extensive natural regions (e.g., trees, water, islands, farmland, snow, and wetlands) and small or structurally detailed man-made objects (e.g., vehicles, planes, wind turbines, tennis courts, and baseball diamonds). Across the evaluated scales, SCAD consistently concentrates high-affinity responses on the ground-truth target regions while suppressing background activations. At finer resolutions ($r=4, 8$), the heatmaps retain clear target boundaries and fine structural details, such as wind turbine blades and aircraft outlines. At coarser resolutions ($r=16, 32$), the responses remain concentrated in the target regions, including those corresponding to small vehicles. These observations provide qualitative evidence of the cross-scale semantic consistency achieved with SCAD.

\subsection{Qualitative Examples of Multimodal Dialogues} \label{sec:qualitative_dialogue}
\begin{figure*}
    \centering
    \includegraphics[width=1.0\linewidth]{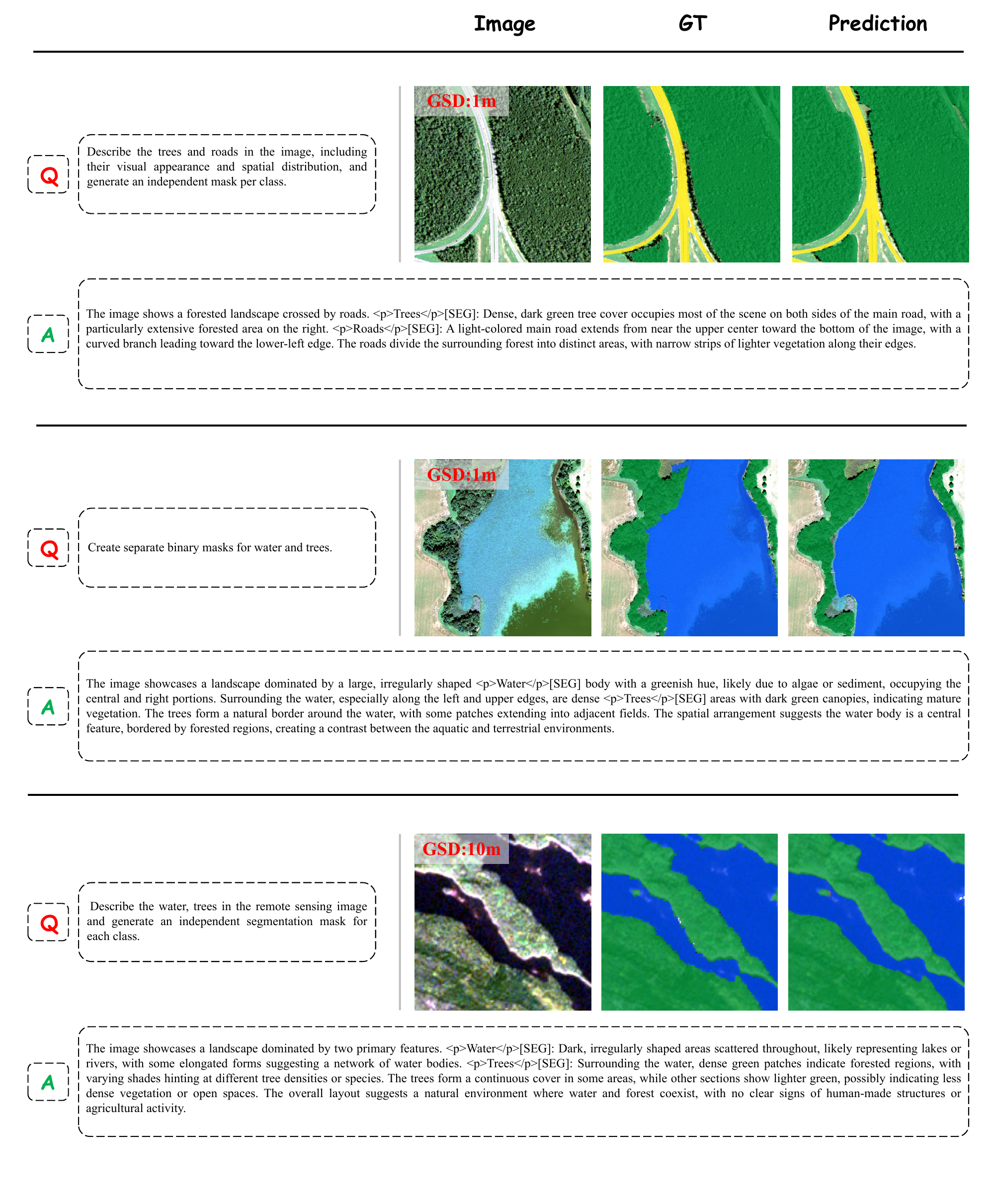}
    \caption{Qualitative multimodal dialogue and semantic segmentation examples of GeoScaleSeg across diverse remote sensing scenes.}
    \label{fig:dialogue_1}
\end{figure*}

\begin{figure*}
    \centering
    \includegraphics[width=1.0\linewidth]{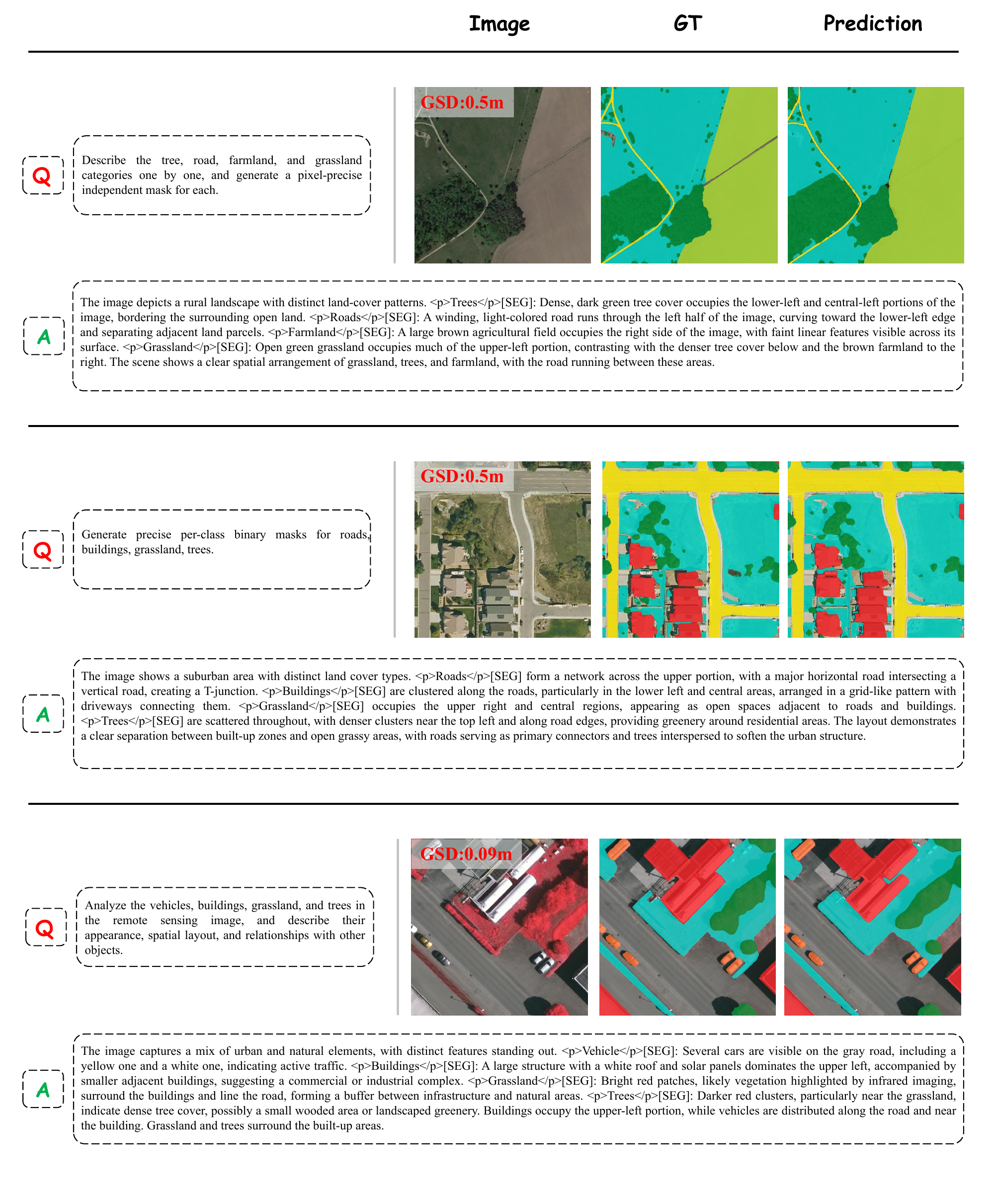}
    \caption{Qualitative multimodal dialogue and semantic segmentation examples of GeoScaleSeg across diverse remote sensing scenes.}
    \label{fig:dialogue_2}
\end{figure*}

Figs.~\ref{fig:dialogue_1} and~\ref{fig:dialogue_2} present qualitative examples of multimodal dialogue with GeoScaleSeg across diverse remote sensing scenes, illustrating its ability to combine instruction-guided textual reasoning with pixel-level mask generation. For prompts ranging from concise segmentation requests to detailed questions about visual appearance, spatial distribution, and relationships between objects, GeoScaleSeg generates coherent, context-aware descriptions interleaved with structured grounding tokens (\texttt{<p>...</p>[SEG]}) that link target mentions to the corresponding segmentation masks. Fig.~\ref{fig:dialogue_1} presents results for two-category scenes, including roads through forests, water bodies bordered by trees, and scattered water bodies amidst forested regions. Fig.~\ref{fig:dialogue_2} presents more complex rural, suburban, and false-color urban scenes, each involving four target categories drawn from vehicles, buildings, roads, farmland, grassland, and trees. Across these examples, the descriptions capture spatial layouts and visual cues, including vegetation highlighted in infrared-based false-color imagery, while remaining consistent with the predicted segmentation masks.

\subsection{Additional Qualitative Results Across Diverse Scenes} \label{sec:qualitative_scenarios}
\begin{figure*}
    \centering
    \includegraphics[width=1.0\linewidth]{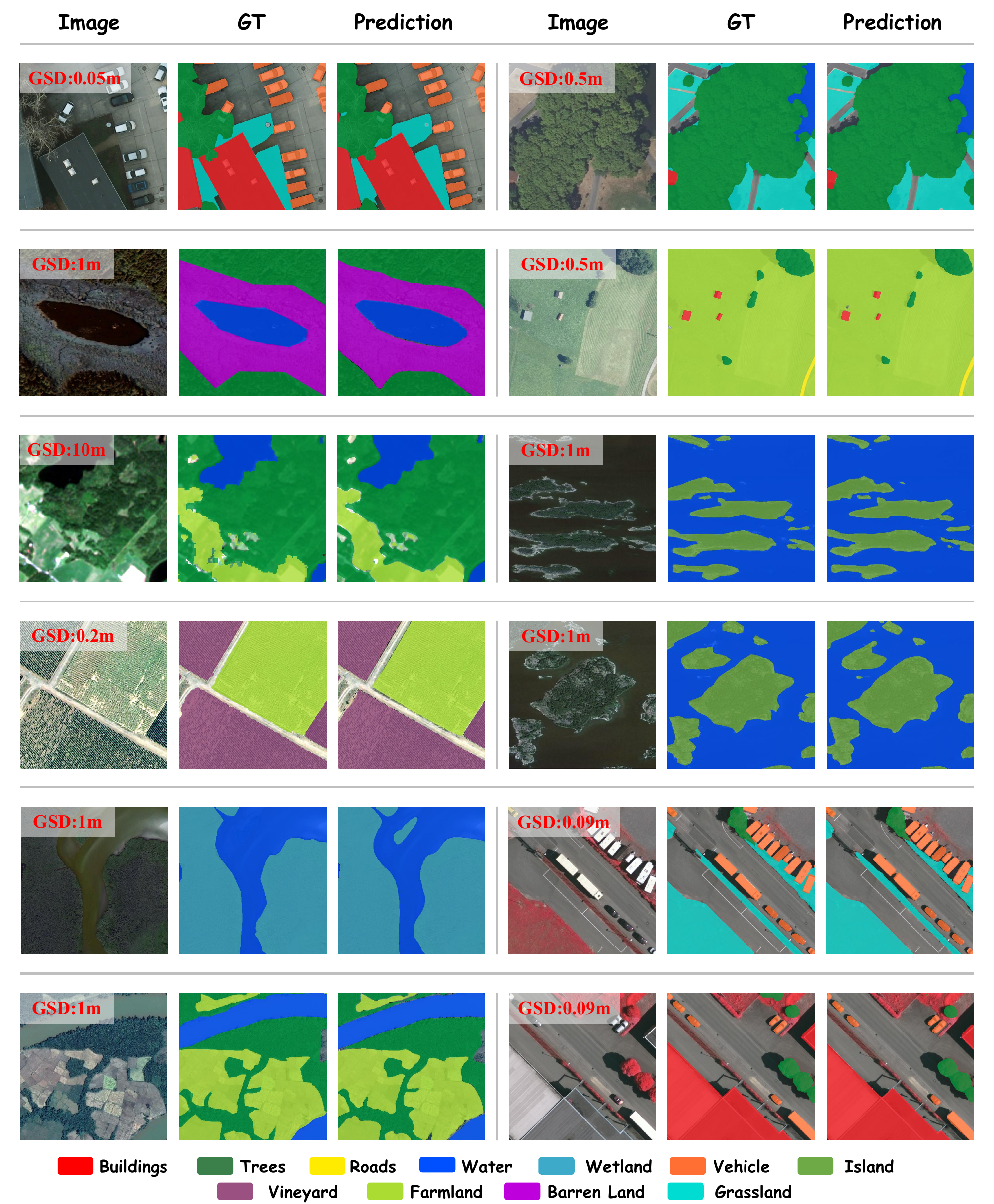}
    \caption{Additional qualitative multi-category segmentation results of GeoScaleSeg.}
    \label{fig:multi_class_seg}
\end{figure*}

\begin{figure*}
    \centering
    \includegraphics[width=1.0\linewidth]{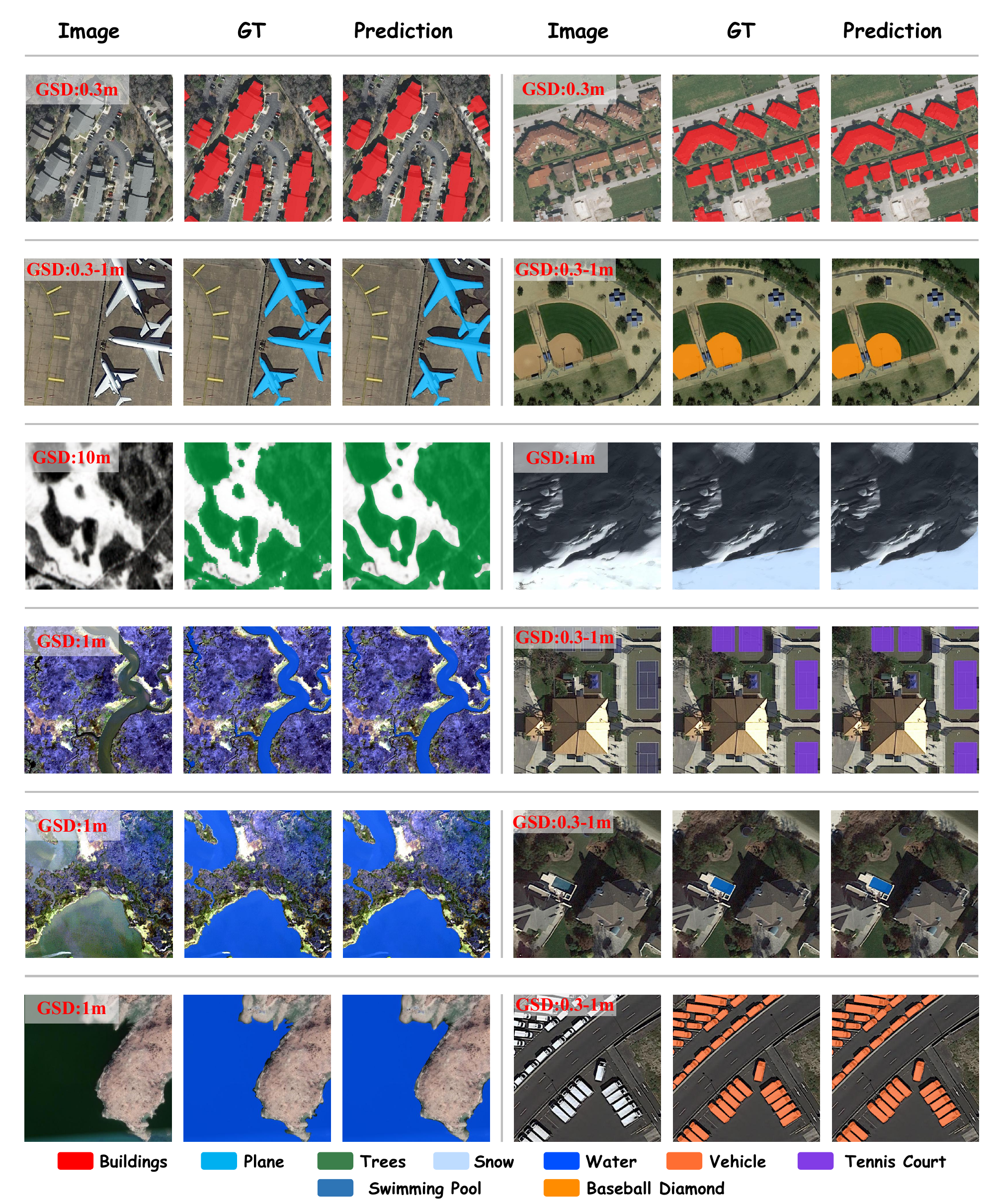}
    \caption{Additional qualitative single-category segmentation results of GeoScaleSeg.}
    \label{fig:single_class_seg}
\end{figure*}

Figs.~\ref{fig:multi_class_seg} and~\ref{fig:single_class_seg} present additional qualitative segmentation results for GeoScaleSeg in both multi-category and single-category settings across diverse remote sensing scenes, spatial resolutions, and image representations, including standard RGB and false-color imagery. In the multi-category setting (Fig.~\ref{fig:multi_class_seg}), GeoScaleSeg segments co-occurring categories in complex scenes while preserving clear boundaries between adjacent regions. These scenes include urban blocks containing buildings, trees, grassland, and vehicles, as well as rural and coastal landscapes containing farmland, vineyards, wetlands, barren land, water bodies, and islands. In the single-category setting (Fig.~\ref{fig:single_class_seg}), GeoScaleSeg localizes and segments targets across substantial scale variations, ranging from extensive natural features (e.g., rivers, coastal waters, and snow cover) to man-made objects of varying sizes and spatial densities (e.g., airplanes, baseball diamonds, tennis courts, swimming pools, and closely spaced vehicles). Across both settings, the predicted masks closely match the ground truth, providing qualitative evidence of the robustness and cross-scale adaptability of GeoScaleSeg.

\subsection{Qualitative Comparisons on Referring Segmentation} \label{sec:ref_seg_comp}
\begin{figure*}[!t]
    \centering
    \includegraphics[width=1.0\linewidth]{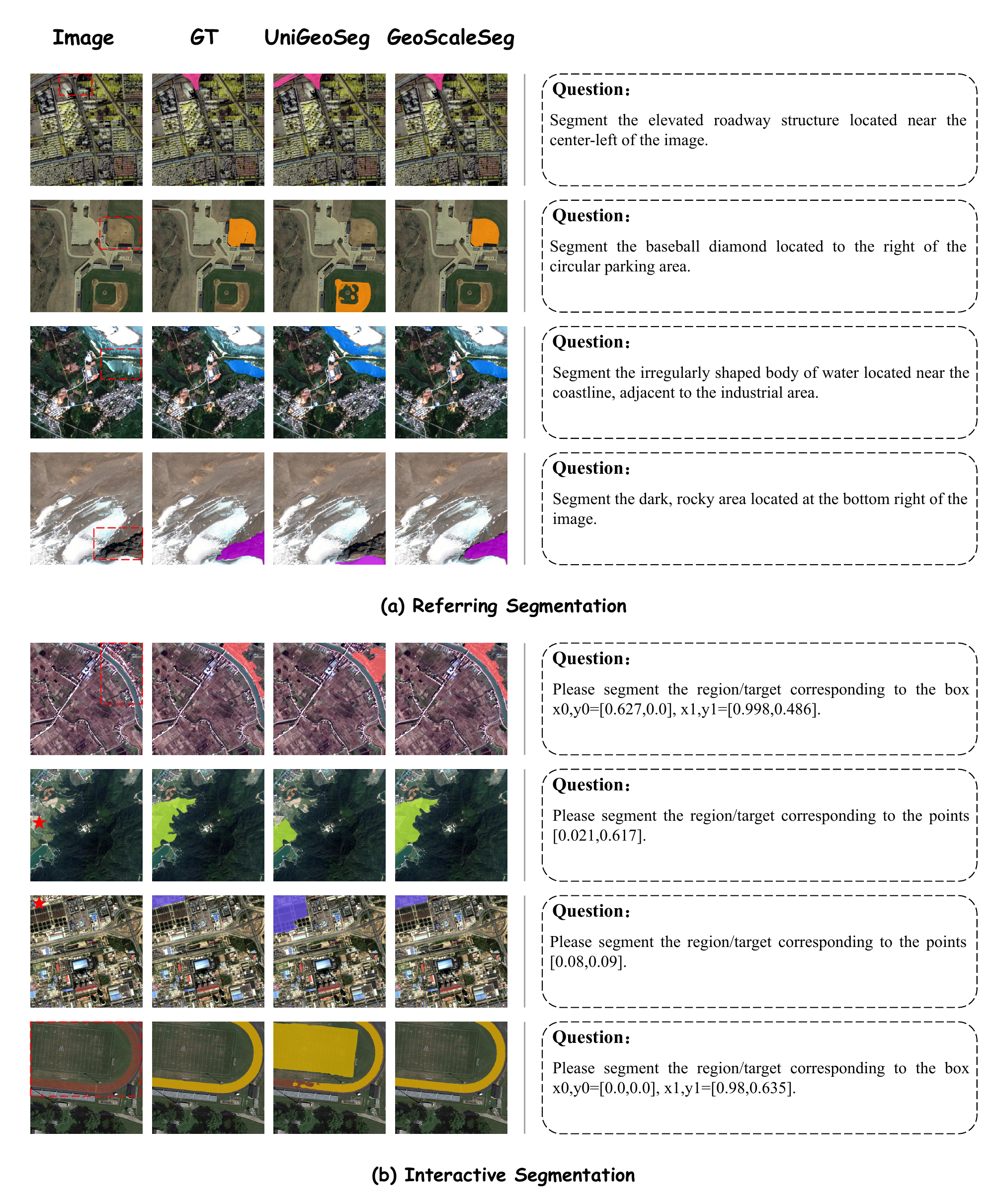}
    \caption{Qualitative comparisons between GeoScaleSeg and UniGeoSeg on (a) referring segmentation and (b) interactive segmentation at GeoSeg-Bench.}
    \label{fig:ref_inter_comp}
\end{figure*}

\begin{figure*}[!t]
    \centering
    \includegraphics[width=1.0\linewidth]{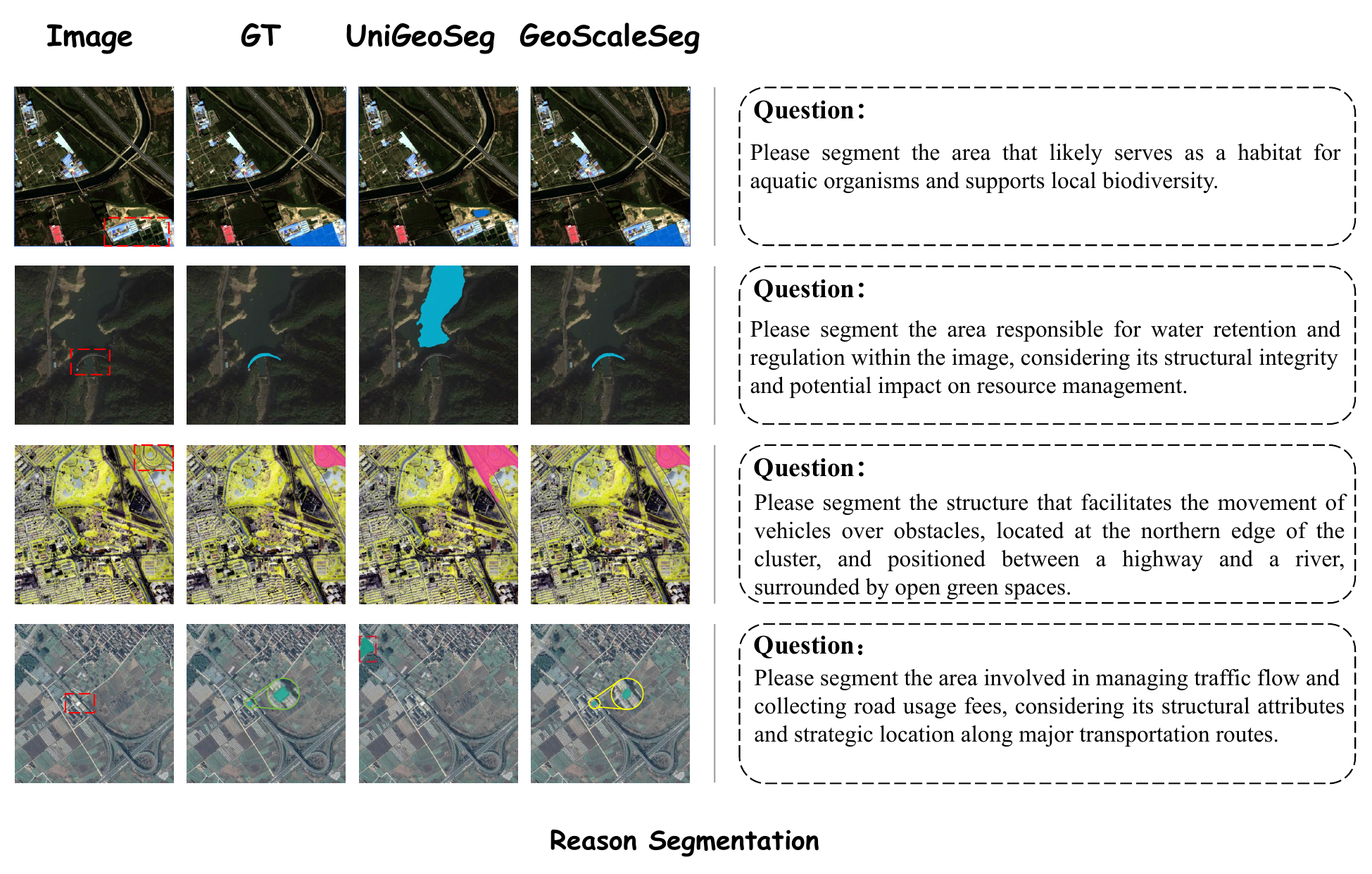}
    \caption{Qualitative comparisons between GeoScaleSeg and UniGeoSeg on reasoning segmentation at GeoSeg-Bench.}
    \label{fig:reason_seg_comp}
\end{figure*}

Figs.~\ref{fig:ref_inter_comp} and~\ref{fig:reason_seg_comp} present qualitative comparisons between GeoScaleSeg and UniGeoSeg on three representative tasks in GeoSeg-Bench~\cite{ni2026unigeoseg}: referring segmentation, interactive segmentation, and reasoning segmentation. For referring segmentation (Fig.~\ref{fig:ref_inter_comp}(a)), GeoScaleSeg correctly identifies targets specified by fine-grained spatial relations and visual attributes, including the baseball diamond to the right of the circular parking area and the dark rocky region in the lower right of the image. In these examples, UniGeoSeg selects incorrect targets or produces incomplete masks. For interactive segmentation with point and bounding-box prompts (Fig.~\ref{fig:ref_inter_comp}(b)), GeoScaleSeg produces masks that closely follow object boundaries. In the bottom example, it delineates the curved running track, whereas UniGeoSeg incorrectly includes the entire enclosed field. For reasoning segmentation (Fig.~\ref{fig:reason_seg_comp}), GeoScaleSeg more accurately localizes targets specified through implicit semantic cues. GeoScaleSeg accurately localizes the dam rather than the entire reservoir and reduces false positives in transportation and aquatic scenes.
\clearpage
\makeatletter
\setlength{\@dblfptop}{0pt}
\makeatother

\end{document}